# Generalisation of monocular altitude estimation from nadir UAV images across flight sessions: an evaluation with laser rangefinder labels

Ahmet Ertuğrul Arık
Department of Information Systems and Technologies, Cappadocia University, 50420 Nevşehir, Türkiye
Corresponding author: Ahmet Ertuğrul Arık; Email: ertugrul.arik@kapadokya.edu.tr
ORCID: 0000-0002-7952-4311

## ABSTRACT

A single nadir image could give an unmanned aerial vehicle its height above the surface, but published accuracies mostly come from the flights used for training. We collected 20,640 images in 18 flight sessions over Cappadocia, Türkiye, labelled them with the on-board laser rangefinder and tested a vision transformer on sessions excluded from training. At new places in familiar sessions its mean absolute percentage error is 7.4%, against 47.8% for a constant set to the training median. On eight unseen sessions near 300 m the error is 9.5-11.1% and the constant is better (7.5-8.0%); adding three of them to training lowers the error on the other five to 8.1%, still above the constant. With two sessions spanning 66-569 m held out, the model reaches 10.0% and 16.4%, the constant 43.3% and 51.8%. Images convey coarse height to new flights, but a scale error that varies between flights prevents finer estimates.

## 1. INTRODUCTION

An unmanned aerial vehicle (UAV) needs to know its height above the terrain for navigation, mapping and safe operation. A Global Navigation Satellite System (GNSS) gives height above an ellipsoid, not above the ground, and fails under jamming or signal blockage; barometers drift with weather and measure height relative to the take-off point; laser and radar altimeters add cost, weight and power, and many small platforms carry none (Lu et al., 2018). The barometric error arises because the altimeter is calibrated to a standard atmosphere, so that its reading follows the pressure and temperature at sea level (Matyja et al., 2024). In a flight test of low-cost GNSS receivers and barometers, the barometers gave no absolute height until they had been calibrated against the other sensors in flight; the heights then agreed to 1.5-2.1 m (median standard deviation among sensors) between 79 and 2,194 m, and below 66 m, over the sea, multipath biased the GNSS heights (Albéri et al., 2017). Terrain-referenced navigation, which matches laser or radar ranges to an elevation model, depends on such altimeters entirely (Kim et al., 2018; Carroll and Canciani, 2021). A camera is already on board almost every UAV. If the height above the surface could be read from a single nadir image, it would provide an independent measurement at no hardware cost.

The physical basis for such a measurement is weak but real. A nadir image contains no metric information by itself: the same picture can be produced by a small scene seen from low altitude or a large scene seen from high altitude. A learned estimator therefore relies on the apparent size and texture of familiar objects, such as buildings, roads, trees, field patterns and rocks, together with image sharpness and atmospheric cues. Whether these cues are stable from one flight to the next is an empirical question, and it decides whether the method can be used in practice.

In an earlier study (Arık, 2026) we trained a ResNet50 regressor on nadir images from two consumer UAVs and reported mean absolute errors of 4-6 m. Two properties of that study limit what can be concluded from it. The labels were derived by subtracting a 30 m digital elevation model (DEM) from the GNSS altitude in the image metadata, so errors of the DEM and of the GNSS height entered both training and evaluation. In addition, training and validation images were a random split of augmented views, and the results on the separate test set of 1,781 images were reported for urban and rural scenes but not by flight or day. The present paper addresses both points and changes the question from how accurate the model is to how well the accuracy transfers.

To answer it we assembled 20,640 nadir images from 18 flight sessions, each labelled with the range measured by an on-board laser rangefinder and checked against an independent range. The evaluation separates new places on familiar days from entire sessions that the model has never seen, and one group of five sessions was flown only after the model had been selected. Every main result is compared with a constant prediction that uses the training labels but not the image, because a low percentage error means little when the flights of a test session all take place at nearly the same height. Within this frame we measure how much accuracy is lost on unseen sessions, ask whether the image carries the height to a new session when that height varies widely, test which measures reduce the loss, and examine how the remaining error is distributed over sessions, flights and frames, including what a small number of laser references can correct.

## 2. RELATED WORK

Learning the altitude of a UAV from the appearance of a downward-looking image goes back at least to Cherian et al. (2009), who regressed altitude from image texture and tested the method with a helicopter flying in a laboratory. Geometric alternatives recover height from optical flow and vehicle motion; Campos et al. (2016) did so for terrain following and validated against a lidar rangefinder, at heights below 25 m. For a fixed camera the ground sampling distance is equivalent to altitude, and Lee and Sull (2019) estimated it from a single overhead image with a network. More recent work regresses altitude with convolutional networks, alone or fused with inertial data (Zhang et al., 2021; Piyakawanich and Phasukkit, 2024; Arik, 2026), estimates it from a pair of overlapping frames with a stereo-matching network (Khurshid et al., 2024), or obtains height as a by-product of matching UAV images to satellite imagery (Yang et al., 2024a). Khurshid et al. (2024) made ten flights between 100 and 280 m over one site, labelled each with its nominal height, and report a mean absolute error of about 4.6 m at two heights withheld from training, after images without prominent features had been removed from the data.

The closest studies to ours estimate altitude from a single nadir image in order to normalise scale for map-based localisation. Shao et al. (2027) train on satellite crops rescaled to simulate altitude and report mean absolute errors of 16-17 m on synthetic queries and 45-48 m on real flights, where the reference is barometric altitude minus a DEM. He et al. (2026) retrieve the height from a database with 50 m steps using a frozen DINOv2 backbone, with average errors of 44 m on simulated and 94 m on real flights; on the real flights two depth foundation models are off by more than 200 m. The step from synthetic to real images thus costs a factor of two to three in both studies. Three features are common to this literature. The reference altitude is derived from GNSS or barometric altitude minus a DEM, taken from the planned height, or not stated; only Campos et al. (2016) used a laser, at low height. Accuracy is measured within one dataset or site, and the way training and test images were separated is often not described. None of the studies we found reports accuracy on flight days excluded from training, and we are not aware of earlier work with laser-ranged labels at ranges of hundreds of metres.

Altitude estimation can also be seen as a degenerate case of monocular depth estimation, with a single metric value per image. Single-image depth networks (Eigen et al., 2014) recover depth only up to an unknown scale unless trained with metric supervision; mixing datasets with scale- and shift-invariant losses was the key to cross-dataset transfer (Ranftl et al., 2022), and foundation models followed the same route (Yang et al., 2024b). Metric variants resolve the ambiguity by conditioning on, or estimating, the camera intrinsics (Yin et al., 2023; Piccinelli et al., 2024; Bochkovskii et al., 2025). For UAV imagery, depth has been learned without labels from video (Madhuanand et al., 2021) and benchmarked against lidar (Hermann et al., 2024); Florea and Nedevschi (2025) recover the metric scale of a relative depth map at inference time by aligning it with a global DEM, which is close in spirit to the calibration we study in Section 5.3. A parallel line of work predicts object height from a single overhead image, where transfer between cities has been identified as the main difficulty (Xiong et al., 2023), and regresses canopy height from imagery with self-supervised transformer features and lidar supervision (Tolan et al., 2024). The scale that many of these methods factor out is exactly the quantity we want. As feature extractors we use the self-supervised transformers DINOv2 (Oquab et al., 2024) and DINOv3 (Siméoni et al., 2025), the latter also in a variant pretrained on satellite imagery.

How accuracy is measured matters as much as the network. Accuracy on a random split overstates performance when test data are spatially or temporally close to the training data (Roberts et al., 2017; Ploton et al., 2020), and validation schemes that leave out whole locations or time steps are used for that reason (Meyer et al., 2018). For drone imagery, Kattenborn et al. (2022) showed that random hold-outs overestimated the performance of a segmentation network by up to 28% compared with spatially blocked hold-outs, that autocorrelation is higher within an acquisition than between acquisitions, and recommended testing on independent acquisitions. That models trained on one image or region degrade on another because acquisition and atmospheric conditions differ is a long-standing observation in remote sensing (Tuia et al., 2016); training on several sites together can recover the loss (Weinstein et al., 2020), and for UAV images altitude, weather and viewing angle have been treated explicitly as domains (Wu et al., 2019). Seasonal change is a known obstacle for visual terrain-relative navigation (Fragoso et al., 2021). In computer vision more broadly, models lose accuracy on newly collected test sets and under temporal shift (Recht et al., 2019; Koh et al., 2021; Yao et al., 2022), and robustness to common corruptions can be improved by augmentation (Hendrycks and Dietterich, 2019), which motivates one of our experiments. The present study applies this line of reasoning to image-based altitude estimation, where, to our knowledge, it has not been applied before.

## 3. DATA

All images were taken with the wide camera of a DJI Matrice 4E (5280 × 3956 pixels, 12.29 mm focal length, 24 mm equivalent; calibrated focal length 3725 pixels). The aircraft carries a laser rangefinder (LRF) aligned with the camera axis and writes its reading into the metadata of every image. The label of an image is this range, in metres: the distance from the camera to the first surface at the image centre, whether ground, roof or tree canopy. No DEM, GNSS height or scale coefficient is involved. We keep an image only if the rangefinder status is normal, the range is positive, and the gimbal pitch is within 1° of nadir. We use the word altitude in this sense throughout. It differs from height above ground level over a building, where the label is the distance to the roof, and over a steep slope, where it is the distance to the point under the camera and not the mean terrain height in the footprint. It is the quantity that a laser altimeter would report and that terrain-relative navigation uses.

The images come from 18 sessions flown between 19 September and 25 November 2026 around Ürgüp, Mustafapaşa, Karlık and the Damsa valley in Cappadocia (Table 1, Figure 1). The landscape is semi-arid steppe with eroded tuff valleys, cropland, orchards, villages and a reservoir. Nine sessions with 26 flights and 13,312 images form the development set, whose ranges extend from 7 to 569 m (median 280 m) because it includes flights at widely different heights. Two sessions flown over a wide span of heights are used for a separate experiment in Section 5.1: MP (9 October, Mustafapaşa, 66-419 m) and UR (23 October, Ürgüp, 71-569 m). Three sessions over the Damsa valley, flown after the development set was frozen, form unseen set A with 2,851 images: D1 (31 October, around noon), D3 (31 October, late afternoon) and D4 (1 November). Their areas adjoin from north to south. D1 and D3 share a calendar date but were flown more than two hours apart, with centres 3.9 km from each other; the centre of D4 is 2.2 km from that of D3. Another Damsa session, D2 (25 October), whose area borders on D1, belongs to the development set.

Table 1. Flight sessions of 2026 and the split of their images.

| ID | Area | Date | Local time | Set | Flights | Images | Train. | Val. | Test | Buffer | Range (m) | Median (m) |
|---|---|---|---|---|---|---|---|---|---|---|---|---|
| - | Mustafapaşa | 19 Sep | 11:07-11:16 | dev. | 1 | 60 | 23 | 10 | 16 | 11 | 236-506 | 484 |
| - | Derebağ | 20 Sep | 14:26-14:45 | dev. | 3 | 114 | 79 | 22 | 0 | 13 | 159-412 | 202 |
| MP | Mustafapaşa | 9 Oct | 16:09-16:35 | dev. | 1 | 1,576 | 1,135 | 104 | 83 | 254 | 66-419 | 279 |
| - | Ürgüp | 10 Oct | 14:50-16:33 | dev. | 4 | 965 | 657 | 64 | 78 | 166 | 279-379 | 338 |
| - | Mustafapaşa | 20 Oct | 14:34-16:09 | dev. | 3 | 1,421 | 973 | 102 | 69 | 277 | 102-138 | 120 |
| - | Karlık | 21 Oct | 15:07-16:53 | dev. | 4 | 962 | 684 | 48 | 68 | 162 | 30-486 | 274 |
| UR | Ürgüp | 23 Oct | 15:58-16:49 | dev. | 2 | 1,242 | 828 | 126 | 123 | 165 | 71-569 | 334 |
| - | Karlık | 24 Oct | 13:28-15:30 | dev. | 4 | 5,842 | 4,000 | 407 | 522 | 913 | 7-475 | 281 |
| D2 | Damsa valley | 25 Oct | 15:11-16:59 | dev. | 4 | 1,130 | 697 | 117 | 84 | 232 | 231-328 | 297 |
| D1 | Damsa valley | 31 Oct | 12:12-13:43 | A | 4 | 956 | 0 | 0 | 956 | 0 | 230-320 | 286 |
| D3 | Damsa valley | 31 Oct | 15:55-17:08 | A | 3 | 818 | 0 | 0 | 818 | 0 | 243-329 | 290 |
| LA | Factory campus | 31 Oct | 11:45-11:48 | low | 1 | 210 | 0 | 0 | 210 | 0 | 27-45 | 39 |
| D4 | Damsa valley | 1 Nov | 14:16-16:02 | A | 4 | 1,077 | 0 | 0 | 1,077 | 0 | 248-348 | 313 |
| D5a | Damsa valley | 18 Nov | 11:21-12:38 | B | 4 | 409 | 0 | 0 | 409 | 0 | 249-332 | 290 |
| D5b | Damsa valley | 20 Nov | 09:40-11:16 | B | 4 | 1,000 | 0 | 0 | 1,000 | 0 | 235-334 | 296 |
| D6 | Damsa valley | 20 Nov | 15:36-16:44 | B | 3 | 828 | 0 | 0 | 828 | 0 | 236-334 | 298 |
| KT | Karlık-Tağar | 22 Nov | 12:22-13:53 | B | 4 | 939 | 0 | 0 | 939 | 0 | 215-333 | 291 |
| D7 | Damsa valley | 25 Nov | 12:26-14:35 | B | 5 | 1,091 | 0 | 0 | 1,091 | 0 | 201-339 | 304 |
| Total | | | | | 58 | 20,640 | 9,076 | 1,000 | 8,371 | 2,193 | | |

Range: laser range of the images used. Training, validation, test and buffer images are those of the baseline split; all images of the unseen and low-altitude sessions are test images.

Unseen set B was flown between 18 and 25 November, after model selection had been completed on 13 November, and no model in this paper was trained, tuned or selected on it. It contains 4,267 images from 20 flights in five sessions: D5a and D5b cover the same area on 18 and 20 November, D6 and D7 lie further south in the valley, and KT covers the area between Karlık and Tağar, where some of its flight lines cross development flights. All sessions of sets A and B were mapping flights at roughly 300 m above ground, so their ranges are narrow, 230-348 m in set A and 201-339 m in set B. A further session of 210 images over a factory campus at 27-45 m probes extrapolation below the training range; only 11 of the 9,076 training images are below 60 m.

A laser range can be wrong, and a wrong label is worse than a missing one. For the development set, set A and the low-altitude session we therefore computed an independent range for every image from the two neighbouring frames of the same flight. Scale-invariant feature transform (SIFT) features (Lowe, 2004) in the central region of the image are matched to the neighbour, a similarity transform is fitted by random sample consensus (RANSAC) (Fischler and Bolles, 1981), and the shift of the optical centre in pixels is combined with the horizontal baseline between the two camera positions and the calibrated focal length: range = focal length × baseline / shift. Rotation about the optical axis and changes in height do not move the centre point, so the shift reflects horizontal displacement only. Of the 13,314 development images, 12,520 had a usable stereo range, and 98.1% of these agree with the laser within 10%. The median absolute difference is 1.2%, and 48 images differ by more than 20% (Figure 2, Table S1). For set B the reference was the distance along the optical axis from the camera position to a 1 m surface model built from the same flights; the median absolute difference is 0.12%. Neither reference is a ground survey, since both are derived from images of the same flights.

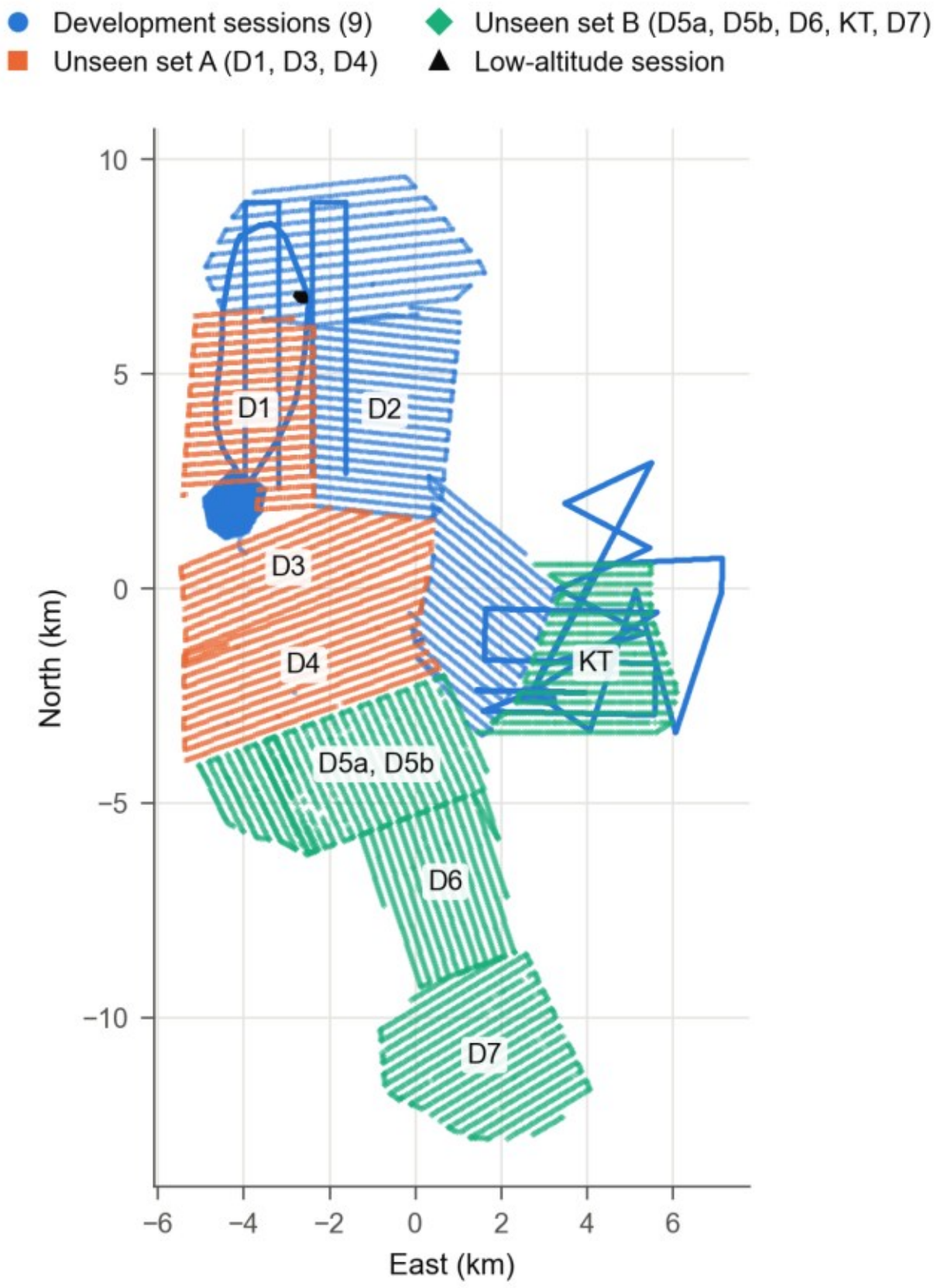

Figure 1. Positions of the 20,640 images. D2 belongs to the development set.

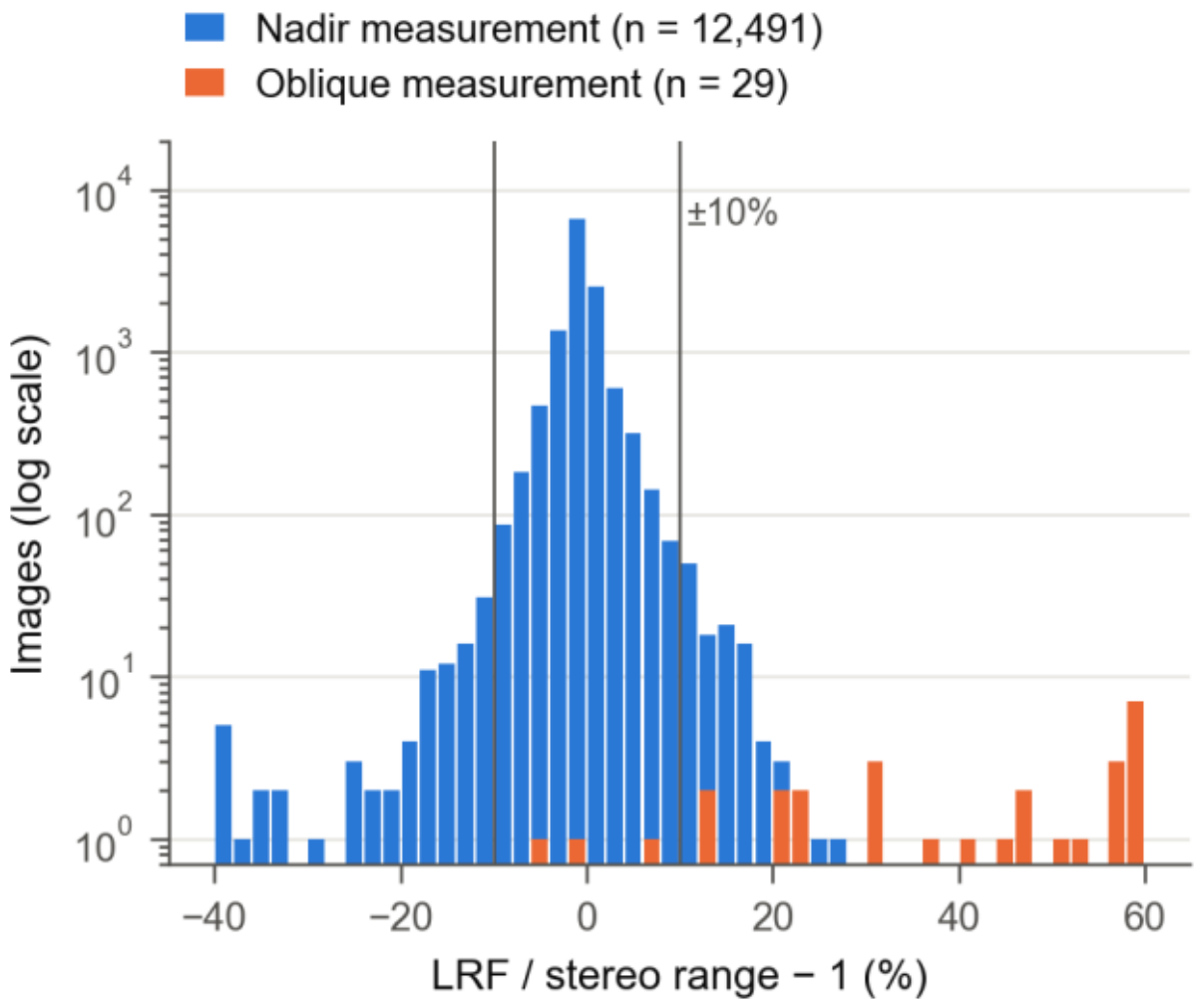

Figure 2. Laser range against stereo range for the development set (n = 12,520). Values beyond the axis are collected in the outer bins.

The audit revealed a systematic failure in flights that alternate between nadir and oblique shots. The rangefinder sometimes fires before the gimbal has returned to nadir, and an oblique range is written into a nadir image. The raw image files record the geographic position of the laser target; when this target lies more than 5° off nadir and more than 5 m from the point under the camera, we classify the measurement as oblique. This affected 31 development images, 5 images of set A and 38 images (0.9%) of set B. In set B the two tests identify the same 38 images: their laser ranges exceed the surface-model range by 16-69%, while none of the other images differs by more than 8.3%. We replaced 34 of the labels in the first two groups with the stereo range, removed 2 development images without a reliable stereo range, and removed the 38 images of set B. All results use these corrected labels. For future data collection we recommend nadir-only flight plans.

Consecutive frames and neighbouring flight lines show almost the same ground, so a random split would place near-duplicates in training and test. We assign each image of the development set to a 250 m square cell according to the ground position of its centre and split by cell with target proportions of 70/15/15. Validation and test images closer than 50 m to a cell of a different split are marked as buffer and used nowhere. The split was extended once as the dataset grew, with the role of earlier images kept, which leaves one test image and two validation images within 50 m of a training image. The result is 9,076 training images (675 cells), 1,000 validation images (141 cells), 1,043 test images (143 cells) and 2,193 buffer images. We call the 1,043 test images the in-distribution test: new places on familiar days. When sessions of set A are later added to training, added images in the cells of the in-distribution test or validation set or within 50 m of their images are moved to the buffer, and so are added images within 50 m of the held-out session. The first of these models, trained with D1 and D3, was built before the first rule existed: 63 of its added images lie in test cells and 53 in validation cells. On the 130 test images of those cells it is not better than the baseline (+0.41 percentage points, interval −0.18 to +0.95; Table S2). For the experiment with varying height the same rule is applied inside the development set: all images of MP or UR leave the training, validation and test sets, and training and validation images of other sessions that share a cell with the held-out session or lie within 50 m of its images become buffer. This leaves 7,297 training images without MP and 7,879 without UR.

## 4. METHOD

The regressor is a Vision Transformer (ViT) with a small head (Figure 3c). The backbone is the DINOv3 ViT of base size with 16-pixel patches (ViT-B/16; 86 million parameters) (Siméoni et al., 2025), pretrained on the LVD-1689M image collection and fine-tuned end to end. The class token and the mean of the patch tokens are concatenated and passed through two fully connected layers of 1,024 units with rectified linear units and a linear output, which gives the natural logarithm of the range; the last layer is initialised with zero weights and a bias equal to the mean log range of the training set. For comparison we train the same head on DINOv2 ViT-S/14 and ViT-B/14 (Oquab et al., 2024) and on DINOv3 ViT-L/16 pretrained on satellite imagery (the SAT-493M collection), and use a ResNet50 (He et al., 2016) from an earlier stage of the project.

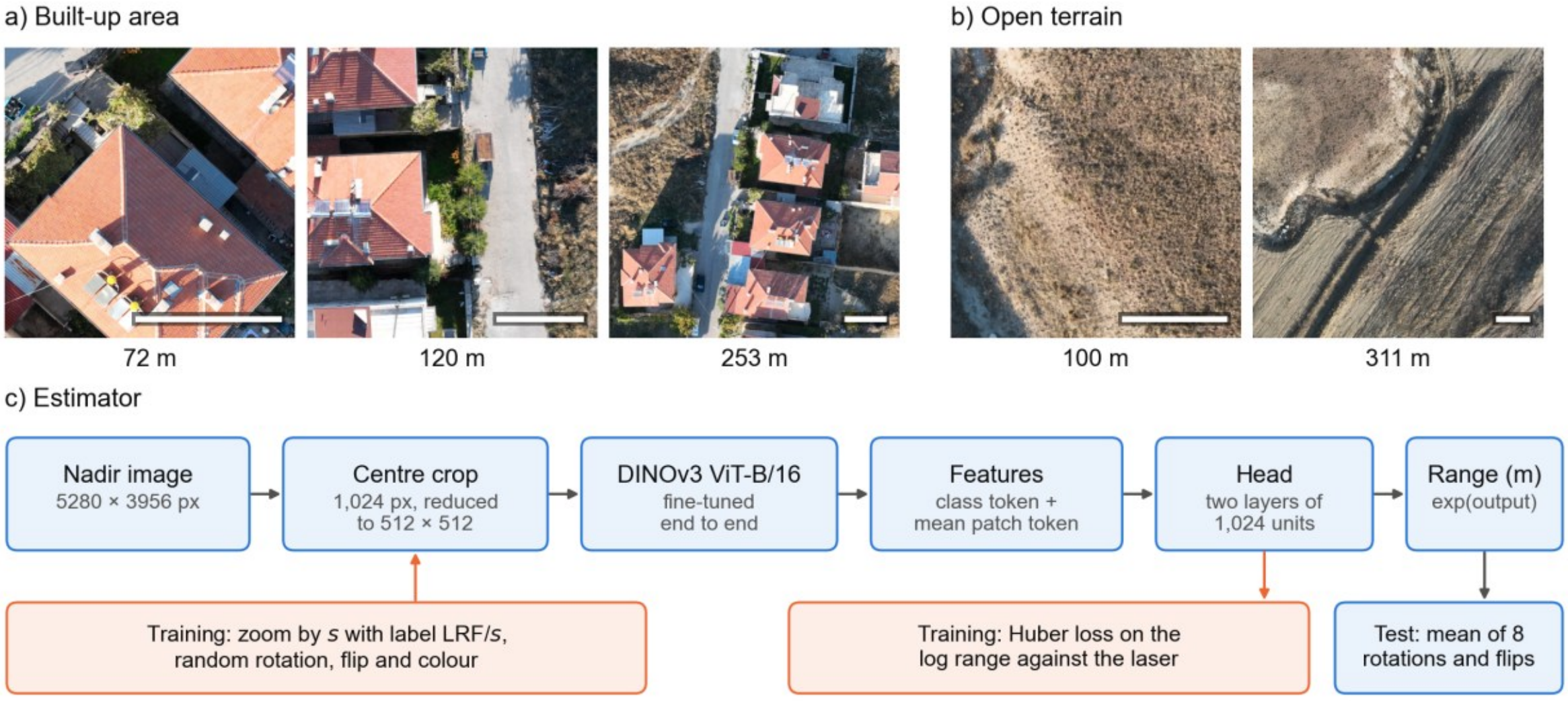

Figure 3. Network input at different laser ranges over (a) a built-up and (b) an open place (bars: 10 m), and (c) the estimator (orange: training only).

The full-resolution image file is decoded and a 1,024-pixel square around the image centre is reduced to $512 \times 512$ by area averaging (518 for DINOv2). No downsampling precedes the crop, because fine detail is a scale cue (Figure 3a and b). Scale is the label, so scale augmentation must change the label consistently. For 25% of training samples the image is used at its native scale. For the rest we draw a target range $T$ uniformly from 60 to 600 m, set the scale factor $s = \mathrm{LRF}/T$, clipped to the interval from 0.5 to 2, crop a square of $1{,}024/s$ pixels, resize it to the input size and assign the label $\mathrm{LRF}/s$. Zooming in ($s > 1$) simulates a lower flight and zooming out a higher one. The limits keep the crop inside the sensor after rotation and avoid magnification beyond a factor of two. Each sample is also rotated by a uniformly random angle, which is physically valid for nadir views, flipped horizontally with probability 0.5, and perturbed in brightness ($\pm 0.08$), contrast ($\pm 10\%$) and saturation ($\pm 10\%$).

The transformers are trained with the Huber loss (Huber, 1964) on the log range with $\delta = 0.1$, so that errors are relative and outliers have bounded influence. We use AdamW (Loshchilov and Hutter, 2019) with weight decay 0.05, a learning rate of $2 \times 10^{-5}$ at the final normalisation layer decayed by 0.8 per block towards the input (Bao et al., 2022), $2 \times 10^{-4}$ for the head, one epoch of linear warm-up followed by cosine decay to 1% of the peak, batch size 16, stochastic depth 0.1 and gradient clipping at 1.0; for ViT-L the layer decay is 0.9 and the stochastic depth 0.2. An epoch is defined as 16,000 samples drawn with replacement, independent of the dataset size, and training lasts 30 epochs; the checkpoint with the lowest validation mean absolute error is kept. The recipe with corrected labels and a head computed in 32-bit precision is our baseline. The other backbones in Table 2, and the run marked raw labels, were trained earlier on uncorrected labels with the head in bfloat16, and the ResNet50 was trained with a squared error on the range in metres, a plateau schedule and early stopping after 53 epochs. Differences between backbones therefore include differences in training. The sampling plan and augmentations are seeded, but head initialisation and stochastic depth are not, so two runs of the same recipe differ.

At test time the image is prepared at native scale without rotation, and the predictions, in metres, are averaged over the eight lossless symmetries of the square (four rotations, with and without flip). Consecutive frames of a flight see nearly the same terrain while the aircraft height changes by a known amount, which allows temporal fusion. For frame $i$ we collect its own prediction and those of up to two preceding frames $j$ taken within 10 s, each transferred to frame $i$ by the difference in barometric relative altitude $b$: $p_j + (b_i - b_j)$, where $p_j$ is the prediction for frame $j$. The fused estimate is the median of these candidates. This causal variant can run in flight; a centred variant that also uses the two following frames is reported as an offline reference.

We report the mean absolute error (MAE, metres), the mean absolute percentage error (MAPE) and the median of prediction/LRF, which we call the ratio; a ratio below one means underestimation. The reference for all of them is a constant prediction that assigns the median laser range of the training images of the model in question to every test image: 278 m for the baseline, 282-287 m for the models trained with sessions of set A, and 281 and 271 m for the two models trained without MP or UR. It uses no image and no test or validation label. A model that does not beat it on a given set has not shown that it extracts useful height information there. In the experiment with varying height we add a second reference that uses only the position, the laser range of the nearest training image; a network that merely recognised places would behave like it. For two models on the same images, or a model and the constant, we give the paired difference with a 95% interval from a bootstrap over 250 m cells (2,000 resamples), because images within a cell are not independent.

The bootstrap interval reflects the choice of test cells. It includes neither the randomness of training nor the choice of sessions. To estimate the former we trained the baseline recipe twice. The second run differs from the first by +0.11 MAPE points on the in-distribution test, by −0.60, +0.25 and +0.94 points on D4, D1 and D3, and by +0.19 points on set B. We treat a single-run difference as established only when it clearly exceeds this level, whatever its bootstrap interval says. The selected model was chosen before set B existed. The comparison with the constant and the analyses by range band and by flight were added after the results on both unseen sets were known, and should be read as exploratory. The experiment with varying height was designed after that as well. Its criterion, the difference from the constant with the interval above, was written down before the two models were trained; the comparison with the nearest training image and the breakdown of its images by land cover were added afterwards.

# 5. RESULTS

## *5.1. Error on Unseen Sessions*

On the in-distribution test the baseline reaches an MAE of 16.9 m and a MAPE of 7.4% with a ratio of 1.00, against 47.8% for the constant prediction (Table 2, Figure 4). On set A the same model has an MAE of 32.8 m and a MAPE of 11.1%, and its ratio falls to 0.93. On set B the MAPE is 9.5% and the ratio 0.98 (Section 5.2). The loss on set A is common to all backbones: their MAPE is 1.5 to 1.8 times the in-distribution value, with ratios between 0.90 and 0.96. Stronger features help on both tests, from ResNet50 (9.6% and 14.2%) to the DINOv3 ViT-B baseline (7.4% and 11.1%), but a better in-distribution score does not guarantee a better transfer. The satellite-pretrained ViT-L has the lowest in-distribution error of the earlier models (7.4%) and, among the transformers, the second highest on set A (13.3%).

Table 2. Backbones and the constant prediction on the in-distribution test (n = 1,043), unseen set A (n = 2,851) and the low-altitude session (n = 210).

| | In-distribution test | | | Unseen set A | | | | Low altitude |
|---|---|---|---|---|---|---|---|---|
| Model | MAE (m) | MAPE (%) | Ratio | MAE (m) | MAPE (%) | Ratio | ΔMAPE, model − constant [95% CI] | Ratio |
| Constant, 278 m | 91.20 | 47.76 | 0.968 | 22.76 | 7.51 | 0.944 | | 7.17 |
| ResNet50 | 21.45 | 9.61 | 1.018 | 41.82 | 14.23 | 0.932 | +6.72 [+6.08, +7.39] | 3.10 |
| DINOv2-S | 18.71 | 8.25 | 1.012 | 39.31 | 13.52 | 0.963 | +6.01 [+5.29, +6.74] | 2.86 |
| DINOv2-B | 18.02 | 7.60 | 0.998 | 36.29 | 12.43 | 0.948 | +4.91 [+4.30, +5.53] | 2.80 |
| DINOv3-B (raw labels) | 17.77 | 7.73 | 1.000 | 34.67 | 11.76 | 0.922 | +4.25 [+3.72, +4.79] | 2.82 |
| DINOv3-L (SAT) | 17.00 | 7.40 | 1.016 | 39.11 | 13.31 | 0.904 | +5.80 [+5.19, +6.41] | 2.67 |
| Baseline | 16.92 | 7.38 | 1.001 | 32.84 | 11.13 | 0.927 | +3.62 [+3.11, +4.14] | 2.76 |

Ratio: median of prediction / laser range. The constant is the median laser range of the training images of the baseline. Models above the baseline were trained on uncorrected labels (Section 4).

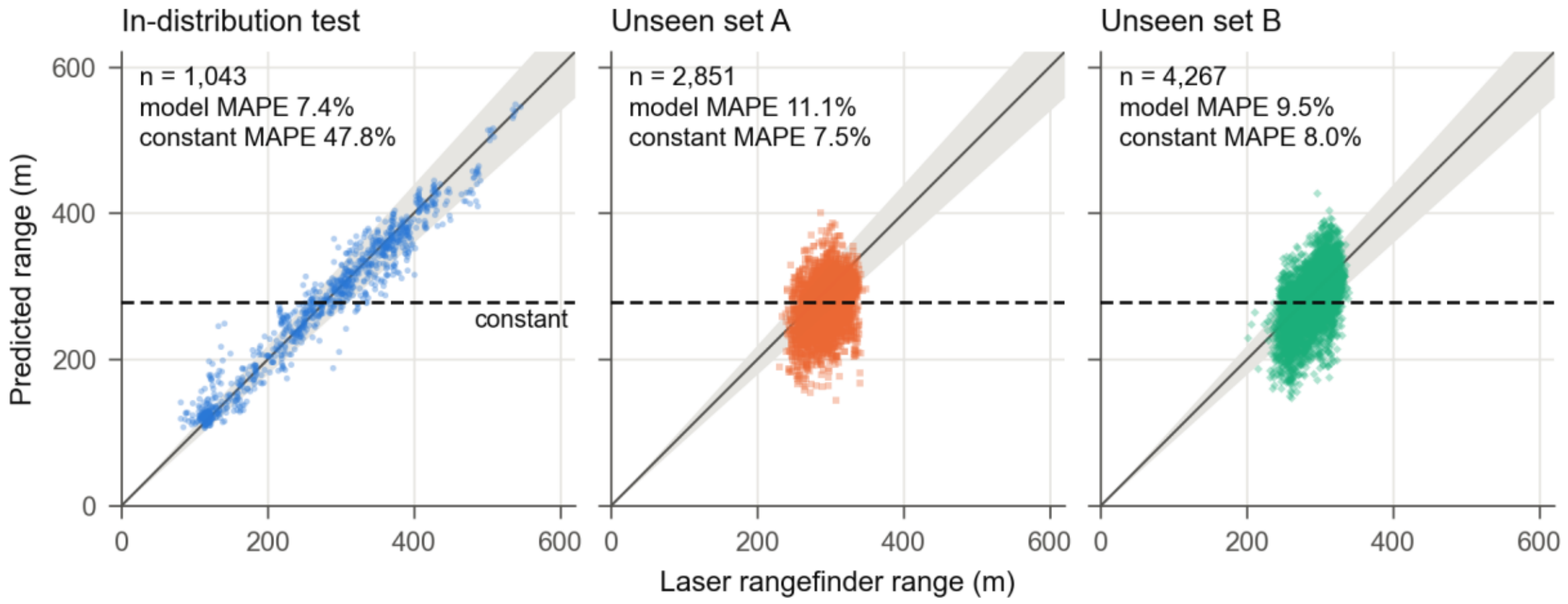

Figure 4. Predicted against laser range for the baseline. Grey band: ±10%; dashed line: training median.

These errors look different next to the constant prediction. On set A the constant has a MAPE of 7.5%, which is 3.6 points lower than the baseline (interval 3.1 to 4.1) and lower than every backbone. On set B it has 8.0%, 1.5 points lower than the baseline (interval 1.1 to 1.9). By session, the baseline beats the constant only on D7, one of eight sessions, and by flight in 8 of 31 cases (Tables S3 and S4). The reason is visible in Figure 4: the unseen sessions were flown at nearly the same height, close to the median of the training data, so a fixed guess is rarely far off, while the predictions of the network scatter around the true range by much more than the range itself varies. The predictions are not unrelated to the range. Their correlation with the laser is 0.32 on set A and 0.54 on set B, but this is too weak to pay for the added scatter and bias.

The narrow range alone does not explain the loss, because the network copes well with the same range on familiar days (Table S5). Between 250 and 350 m its in-distribution MAPE is 5.4%, about half that of the constant (10.0%), and the correlation with the laser is 0.73. In the same band the MAPE is 11.1% on set A and 9.4% on set B. Nor is it a matter of the valley: D2, the Damsa session of the development set next to D1, has a MAPE of 5.6% on its held-out cells. Removing all unseen images that share a cell with a training image or lie within 50 m of one leaves the errors unchanged (11.1% and 9.5%). What changes from the familiar to the unseen sessions is the position and the width of the error distribution. The session medians of the ratio lie between 0.99 and 1.06 on the development sessions, apart from one session with 16 test images, and between 0.89 and 1.06 on the unseen ones, whose distributions are mostly wider as well (Figure 5). Within the unseen sets the ratio decreases with range, from 0.95 at 250-300 m to 0.90 at 300-350 m on set A and from 0.99 to 0.97 on set B, as expected of a regressor that is pulled towards the centre of its training data when its cues are uncertain.

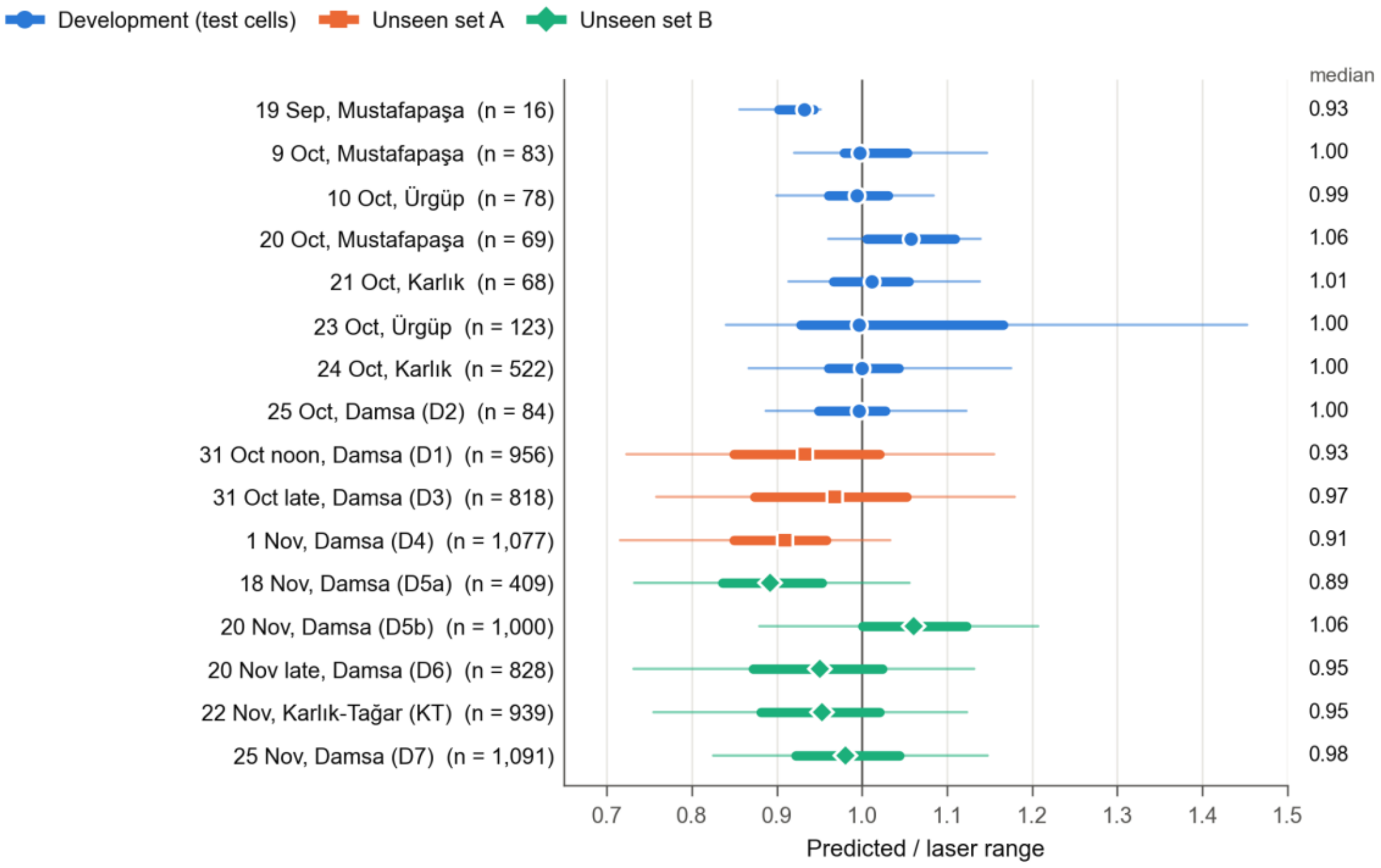

Figure 5. Ratio of predicted to laser range by session for the baseline: median, interquartile range and 5th-95th percentiles.

Because all unseen sessions were flown at nearly one height, they cannot show whether the image carries the height to a new session at all. We therefore held out MP and UR, two development sessions whose height varies widely, one at a time (a third, the session of 24 October, supplies 44% of the training images and was not removed), trained the baseline recipe without the held-out session and tested on all its images (Table 3, Figure 6). The MAPE is 10.0% on MP and 16.4% on UR, against 43.3% and 51.8% for the constants of the same models, a difference of −33.3 points (interval −44.6 to −23.6) and −35.3 points (interval −41.9 to −29.6). The correlation with the laser is 0.96 and 0.94. Recognition of places does not explain this result. Within a session almost every place was seen from one height only, but the surroundings had been photographed in other sessions from other heights, and the range of the nearest training image has a MAPE of 54.1% on MP and 57.1% on UR. Where that range differs from the true one by more than a factor of 1.5, the predictions follow the laser and not the neighbour (Table S6).

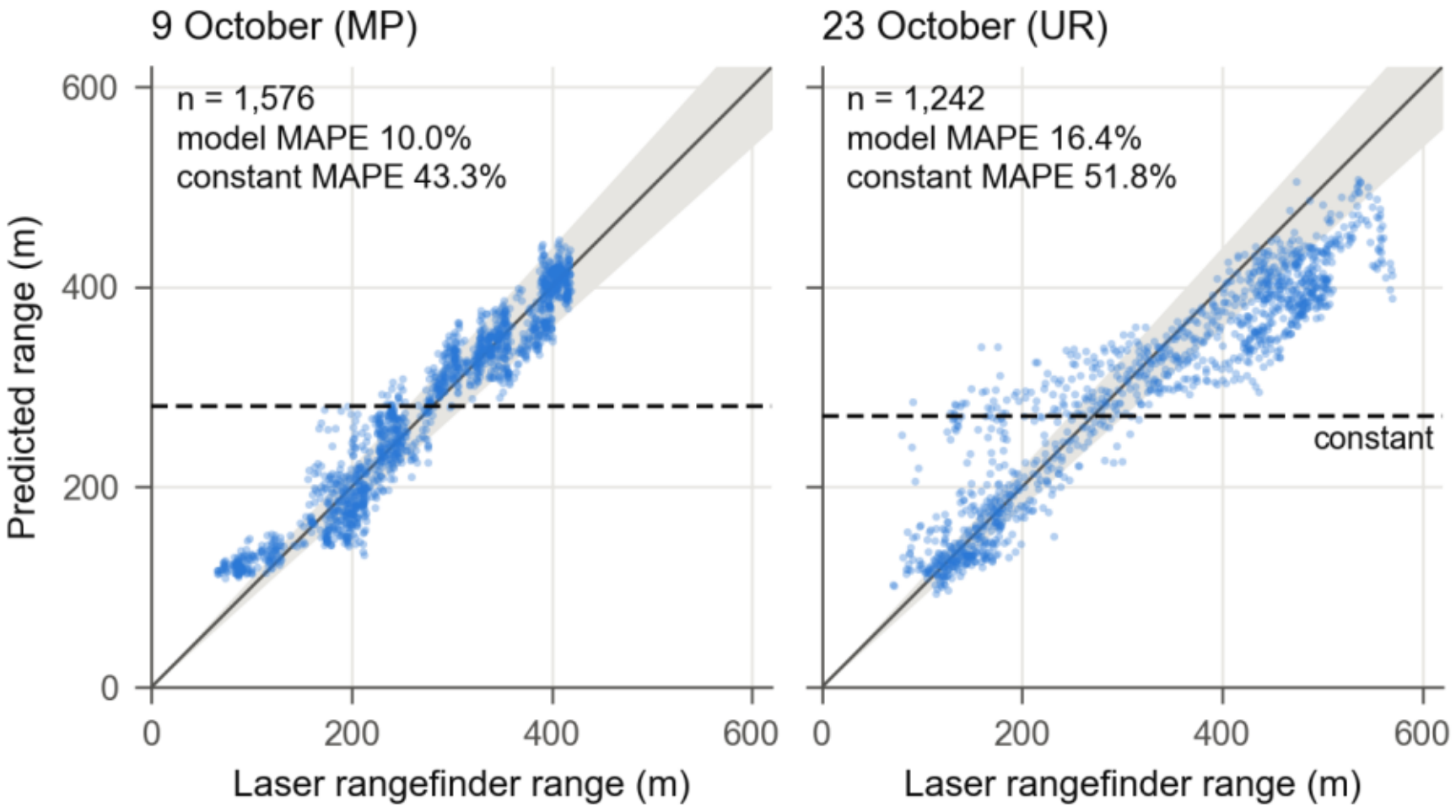

Figure 6. Predicted against laser range for two sessions with varying height, each held out of training. Lines as in Figure 4.

The same experiment shows how coarse the information is. The scale is compressed towards the centre of the training data: the slope of log prediction on log range is 0.85 on MP and 0.77 on UR, ranges below 100 m are overestimated by 42% and 52% (median), and ranges above 450 m, which occur only in UR, are underestimated by 16%. The model trained without UR had seen few such ranges; 1.1% of its training labels exceed 450 m, and 120 of the test images lie beyond its largest label of 496 m. Not having seen the session also costs accuracy. On the 123 in-distribution test images of UR this model has a MAPE of 24.9%, against 15.3% for the baseline, which was trained on other images of the same session (+9.7 points, interval 3 to 18); for MP the difference is +2.1 points on 83 images in seven cells, too few for a firm statement. A small part of this cost may come from the smaller training sets, since the error on the other sessions rises as well, by 0.6-0.7 points. Finally, among the images whose range lies within 10% of the constant, the constant is again the better predictor, with 5.0% in both sessions against 7.2% and 10.6% for the network. Sets A and B thus repeat what is already visible inside these two sessions: the network separates large differences in height, but not differences of a few per cent around the usual flight height.

Table 3. Two sessions with widely varying height, each held out of training and tested on all its images.

| | MP (9 October) | UR (23 October) |
|---|---|---|
| Images (cells) | 1576 (79) | 1242 (114) |
| Laser range (m) | 66-419 | 71-569 |
| SD of the laser range (m) | 97 | 144 |
| Training images | 7297 | 7879 |
| Model MAE (m) | 20.8 | 47.1 |
| Model MAPE (%) / ratio | 10.04 / 1.013 | 16.44 / 0.921 |
| Constant MAPE (%) (training median) | 43.31 (281 m) | 51.77 (271 m) |
| Nearest-image MAPE (%) | 54.08 | 57.07 |
| ΔMAPE, model − constant [95% CI] | −33.28 [−44.63, −23.56] | −35.33 [−41.88, −29.62] |
| ΔMAPE, model − nearest image [95% CI] | −44.04 [−57.07, −32.47] | −40.62 [−48.99, −32.30] |
| $r$ | 0.96 | 0.94 |
| Slope | 0.85 | 0.77 |

Constant: median laser range of the training images of the model in question. Nearest image: laser range of the closest training image, no image content used. Δ: paired difference with a 95% bootstrap interval over 250 m cells. r: Pearson correlation of prediction and laser range; slope: of log prediction on log range.

If the shift were mainly photometric, it should respond to photometric remedies, and we tried two (Table S7). Retraining the baseline with additional random haze, gamma change, blur or sharpening, noise and lossy compression leaves the MAPE on set A unchanged (+0.13 points, interval −0.19 to +0.47), moves the ratio only from 0.927 to 0.936, and makes the model worse in distribution (+0.90 points, interval +0.24 to +1.58). Contrast-limited adaptive histogram equalisation (Zuiderveld, 1994) applied at test time to the input of the raw-label run, without retraining, deepens the underestimation: its MAPE on set A rises by 6.6 points at the default clip limit and by 3.9 points at a mild setting. Neither intervention corrected the bias.

The error also depends on what the image shows (Table S8, land cover from the WorldCover 2021 map of the European Space Agency (Zanaga et al., 2022)). In distribution the baseline is most accurate over built-up areas (5.0%), where buildings and roads supply objects of known size, and least accurate over cropland (12.5%). On set A the worst class by far is open water, a reservoir without texture (29.0%, ratio 0.71), followed by tree cover (17.2%). Water accounts for only 42 images, and the constant is better than the baseline in every land-cover class of set A. Built-up areas are almost absent there (16 images) and on set B (43 images), but the held-out sessions MP and UR include two towns, and the advantage persists on them: the MAPE is 7.3% over built-up areas and 15.3% where less than 5% of the ground is built up. Part of this gap comes from range, because the towns were mostly seen from greater heights. Within the same session and the same 50 m range band the difference is 3.8 points (interval 2.0 to 5.6); it is 6.9 points on UR and only 1.5 points on MP, where the interval includes zero. With two towns this remains an indication rather than a general result. On the low-altitude session every model overestimates the range by a factor of 2.7 to 3.1. The models do not extrapolate below the range they were trained on, although the scale augmentation nominally covers 60 m and above.

### *5.2. Adding Flight Sessions to Training*

Since image-level measures failed, we added flight sessions to the training set, first with one session of set A left out at a time (Table 4). With D1 and D3 added, the MAPE on D4 falls from 11.2% to 8.2% (−2.93 points, interval −3.38 to −2.52), about five times the difference between the two baseline runs on this session. With D3 and D4 added, the MAPE on D1 falls from 11.6% to 9.6% (−1.93 points, interval −2.96 to −0.95; rerun +0.25). With D1 and D4 added, the MAPE on D3 falls from 10.6% to 9.5% (−1.12 points, interval −1.91 to −0.31), but the rerun differs by +0.94 points here, so this improvement is weak evidence. The gain on D4 does not come from proximity to the added data: it is 2.3 points for images within 250 m of an added image and 4.1 points for those more than 2 km away, where the baseline error is also larger (Table S2). Only the model tested on D4 beats its own constant, by 0.8 points (interval 0.1 to 1.5). On D1 and D3 the constants reach 5.5% and 5.7%, about 4 points better than the networks.

The selected model was trained with all three sessions of set A and a longer schedule (20,800 samples per epoch, checkpoint of epoch 15), and set B is its first test on sessions it has not seen (Table 5, Figure 7a; all values by session in Table S9). Its MAPE is 8.1% with a ratio of 1.04, which is 1.39 points better than the baseline (interval 1.06 to 1.73) and about seven times the difference between the two baseline runs. The other models trained with additional sessions point the same way, with gains between 0.5 and 2.1 points. The lowest error, 7.4%, belongs to the model trained with D3 and D4 only. We report it but do not draw a choice from it, because the order of the models became known only through this test.

Table 4. Leave-one-session-out experiments on set A: MAPE (%) / ratio on the held-out session.

| | D4 (1 November) | D1 (31 October, noon) | D3 (31 October, late afternoon) |
|---|---|---|---|
| Images | 1077 | 956 | 818 |
| Sessions added to training | +D1+D3 | +D3+D4 | +D1+D4 |
| Baseline | 11.17 / 0.910 | 11.55 / 0.933 | 10.59 / 0.968 |
| Rerun | 10.56 / 0.920 | 11.80 / 0.942 | 11.53 / 0.999 |
| With added sessions | 8.23 / 0.934 | 9.62 / 1.081 | 9.47 / 1.026 |
| ΔMAPE, added − baseline [95% CI] | −2.93 [−3.38, −2.52] | −1.93 [−2.96, −0.95] | −1.12 [−1.91, −0.31] |
| ΔMAE (m), added − baseline [95% CI] | −9.02 [−10.37, −7.74] | −6.10 [−9.04, −3.35] | −3.36 [−5.64, −1.03] |
| ΔMAPE, rerun − baseline | −0.60 | +0.25 | +0.94 |
| Constant MAPE (%) (training median) | 9.04 (282 m) | 5.54 (287 m) | 5.72 (286 m) |
| ΔMAPE, added − constant [95% CI] | −0.81 [−1.47, −0.11] | +4.09 [+3.48, +4.70] | +3.75 [+2.99, +4.53] |
| In-distribution ΔMAPE [95% CI] | +0.11 [−0.25, +0.47] | +0.85 [+0.41, +1.34] | +0.70 [+0.16, +1.18] |

Rerun: second run of the baseline recipe. Constant: median laser range of the training images of the model with added sessions. Δ: paired difference in MAPE (percentage points) with a 95% bootstrap interval over cells; the last row is the difference from the baseline on the in-distribution test.

Table 5. Unseen set B: MAPE (%) by session and for all 4,267 images.

| | MAPE (%) by session | | | | | All images | | ΔMAPE [95% CI] | |
|---|---|---|---|---|---|---|---|---|---|
| Model | D5a | D5b | D6 | KT | D7 | MAPE (%) | Ratio | vs baseline | vs own constant |
| Constant, 278 m | 7.17 | 6.76 | 7.31 | 8.20 | 9.92 | 8.03 | 0.938 | | |
| Constant, 287 m | 6.70 | 5.37 | 6.42 | 7.95 | 9.23 | 7.26 | 0.968 | | |
| Baseline | 12.11 | 9.28 | 10.30 | 9.74 | 7.99 | 9.52 | 0.978 | | +1.49 [+1.10, +1.91] |
| Baseline (rerun) | 11.69 | 10.11 | 10.09 | 10.18 | 7.91 | 9.71 | 0.994 | +0.19 [+0.07, +0.32] | +1.68 [+1.25, +2.10] |
| +D1+D3 | 7.59 | 11.50 | 6.89 | 7.05 | 7.69 | 8.28 | 1.022 | −1.24 [−1.55, −0.94] | +0.69 [+0.32, +1.05] |
| +D3+D4 | 4.87 | 9.42 | 6.98 | 7.26 | 6.94 | 7.40 | 1.033 | −2.12 [−2.45, −1.80] | +0.17 [−0.16, +0.49] |
| +D1+D4 | 4.77 | 11.13 | 6.85 | 6.93 | 7.45 | 7.82 | 1.034 | −1.70 [−2.03, −1.36] | +0.53 [+0.19, +0.89] |
| +D1+D3+D4 | 5.15 | 11.41 | 8.87 | 7.82 | 7.77 | 8.60 | 1.055 | −0.92 [−1.32, −0.53] | +1.34 [+0.98, +1.71] |
| Selected model | 4.95 | 10.89 | 7.64 | 7.31 | 7.88 | 8.13 | 1.036 | −1.39 [−1.73, −1.06] | +0.87 [+0.54, +1.23] |
| Selected model, last epoch | 5.77 | 11.87 | 9.07 | 7.91 | 8.40 | 8.98 | 1.064 | −0.53 [−0.95, −0.13] | +1.73 [+1.34, +2.11] |

Models are named by the sessions of set A added to the training set of the baseline; the selected model is +D1+D3+D4 with the longer schedule at its best validation epoch, shown also at its last epoch. The constants are the training medians of the baseline (278 m) and of the models trained with all three sessions (287 m); the last column compares each model with its own constant (278-287 m). Δ as in Table 4.

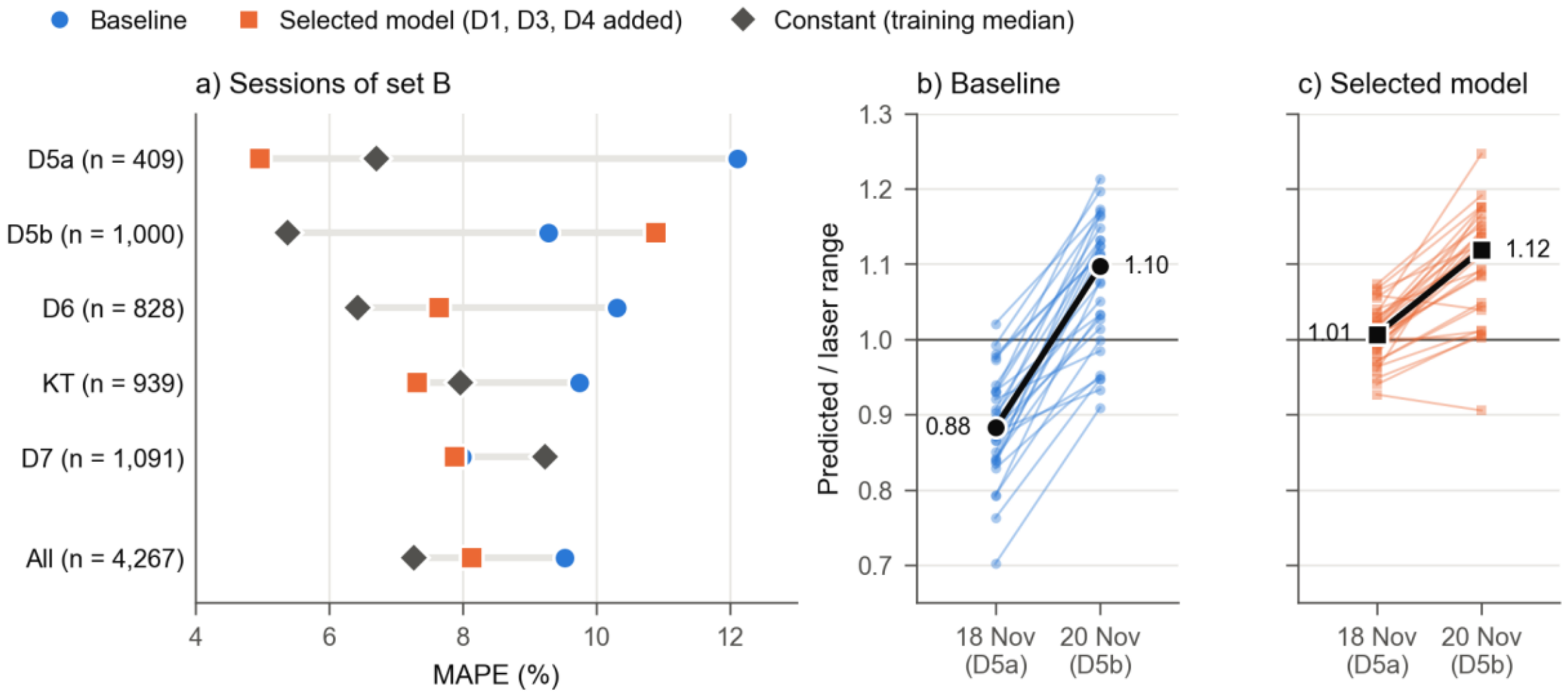

Figure 7. Unseen set B. (a) MAPE by session; (b, c) ratio in the 30 cells shared by D5a and D5b, with the median over images in black.

Better than the baseline does not mean better than no image. The constant of the selected model has a MAPE of 7.3% on set B, 0.87 points lower than the model (interval 0.54 to 1.23), and none of the eight networks beats its own constant on the whole set. The result is not uniform, however. The selected model is better than the constant on D5a (5.0% against 6.7%), KT (7.3% against 8.0%) and D7 (7.9% against 9.2%), and worse on D6 (7.6% against 6.4%) and D5b (10.9% against 5.4%). By flight it wins 11 of 20. D5b decides the total: without it the model has a MAPE of 7.3% and the constant 7.8%. It is also the only session on which every model trained with additional sessions is worse than the baseline. The baseline already overestimates there (ratio 1.06), and the added sessions raise the predictions further. Images near the training data do not matter for these results; without the 388 images that share a cell with the training set or lie within 50 m of it, the MAPE is 8.2% and that of the constant 7.2%.

The added sessions have a price on familiar days. Adding all three sessions of set A (11,779 training images) raises the in-distribution MAPE from 7.38% to 7.89% (+0.51 points, interval +0.03 to +1.01) and shifts the ratio to 1.018 (Table S10). Because an epoch is a fixed number of samples, a larger training set also means that each image is seen less often, 40.8 times over 30 epochs instead of 52.9, and the models with added sessions indeed fit a sample of 662 development training images worse than the baseline (4.2% against 3.5%). To test whether this explains the cost, we retrained the three-session model with 20,800 samples per epoch, which restores 53 views per image. At the last epoch this model fits the training sample as well as the baseline (3.6%), yet its in-distribution MAPE is still 7.82% (+0.44 points, interval +0.09 to +0.81), and on set B it is worse than the checkpoint selected by validation at epoch 15 (9.0% against 8.1%). The epoch-15 checkpoint, which is the selected model, has an in-distribution MAPE of 7.67% (+0.29 points, interval −0.08 to +0.66). Restoring the fit did not restore the test accuracy, so the cost is not caused by under-training. A plausible cause is the changed composition of the training data, in which the share of the largest development session falls from 44% to 34%.

### *5.3. The Scale Error Between Sessions and Flights*

The added sessions changed the size of the bias and also its sign. The baseline underestimates on all three sessions of set A, whereas the models trained with additional sessions overestimate on D1 (1.08) and D3 (1.03) and still underestimate on D4 (0.93). On set B the selected model overestimates in all five sessions, by 1.5% to 9%. Two sessions flown over the same ground show how little of this is due to the terrain (Figure 7b and c, Table S11). D5a and D5b share 30 cells with 136 and 108 images at similar ranges (median 299 and 293 m). In these cells the ratio of the baseline is 0.88 on 18 November and 1.10 on 20 November, and it is higher on the second day in every cell. The second run of the baseline gives the same picture. The selected model moves from 1.01 to 1.12, with a higher ratio in 28 of 30 cells, and its MAPE rises from 3.8% to 11.8%.

What differed between the two days cannot be reduced to one factor. The flights of 18 November took place around noon under an overcast sky, those of 20 November in the morning in sunshine with hard shadows. The focus setting recorded by the camera also changed, from mostly 24 to 28-29, and the shared cells were covered by two flights on the first day and one on the second. The comparison therefore shows that the scale error is attached to the conditions of the flight; it does not show which condition is responsible.

The error is not a single offset per session either (Table S12; flights in Table S4). The median ratios of the flights of one session differ by up to 0.13, and for the selected model on set B 62% of the variance of the flight mean errors lies between flights of the same session. Most of the error is finer still: only 2-13% of the variance of the log ratio lies between the flights of a session, and the standard deviation within flights is 0.06-0.14. A correction at the level of the session can therefore remove only part of the error.

We tested such a correction by multiplying the predictions of a session by $k$ = median(LRF / prediction), computed from a set of reference frames (Figure 8, Table S12). With ten references drawn at random over the session, the MAPE of the models trained with additional sessions falls where the bias is large, from 9.6% to 6.1% on D1, from 8.2% to 6.6% on D4 and from 10.9% to 7.3% on D5b, and changes by less than 0.5 points elsewhere. Three references are too few, because the scatter of single frames makes $k$ itself noisy. References at the start of the flight are unreliable: using the first three frames of each flight, the MAPE on the later frames changes by between −3.2 points (D5b) and +4.5 points (D3), and for the baseline on D1 it nearly doubles, from 11.4% to 21.8%.

If laser references are available, however, they can also be used without the image. Assigning the median of the same ten readings to all other frames gives a lower MAPE than the calibrated network on D3, D5b, D6 and, by a small margin, D1, the same MAPE on D4, and a higher one on D5a, KT and D7. The advantage of the image on the last three is 1.1 to 2.4 points. The network thus adds information beyond the references in some sessions, but not reliably, and we cannot tell in advance in which.

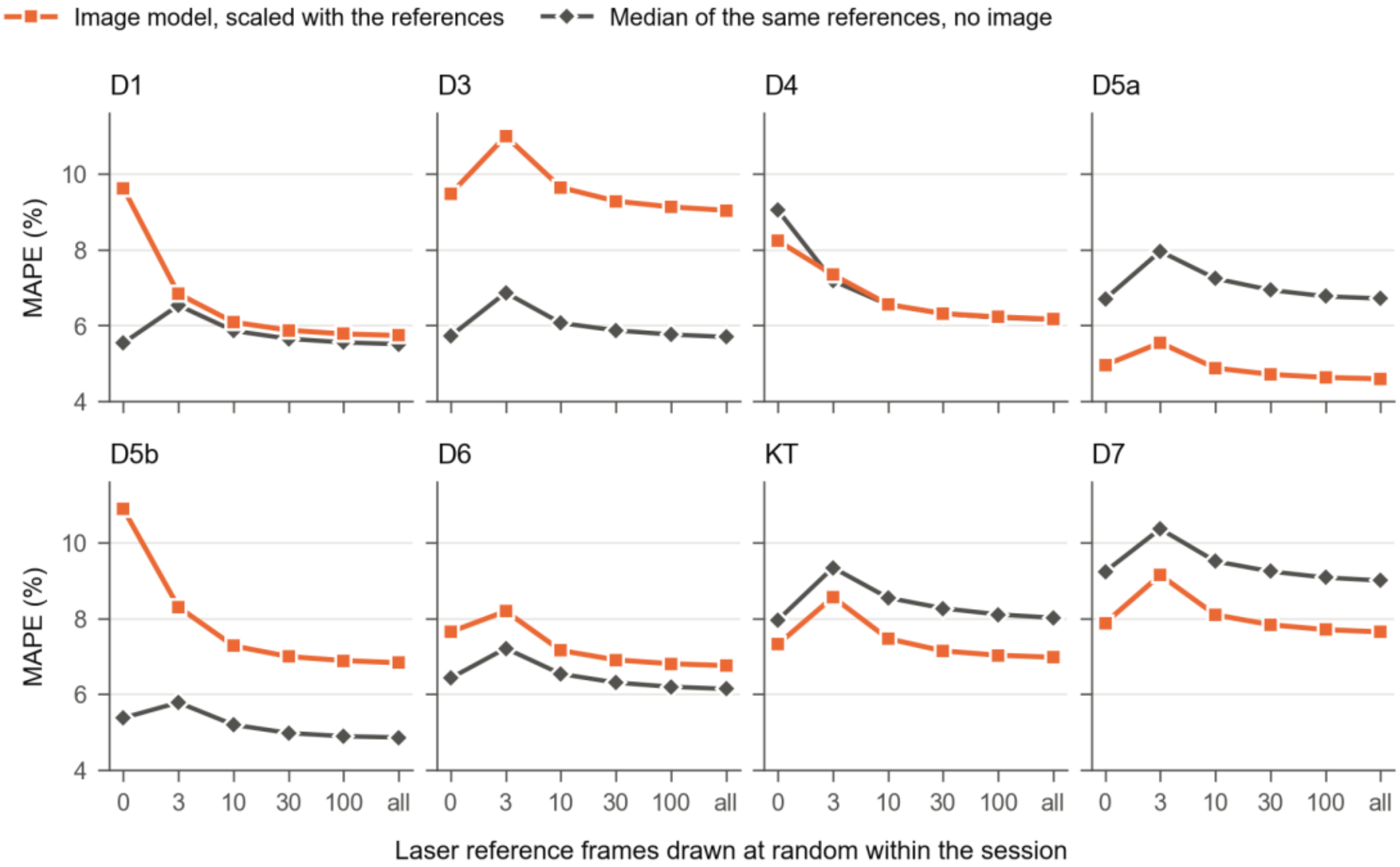

Figure 8. MAPE against the number of laser references (mean of 1,000 draws) for models that had not seen the session. At zero, the uncorrected model and the training median are shown.

Temporal fusion addresses the scatter between frames and leaves the bias as it is (Table S13). For the baseline the causal variant lowers the MAE by 1.05 m in distribution, 1.96 m on set A and 0.89 m on set B. For the selected model it lowers the in-distribution MAE by 1.09 m, to a MAPE of 7.2%, but has no effect on set B (+0.06 m, interval −0.50 to +0.60). The centred variant, which needs the following frames, helps in every case, by 2.7 m for the selected model on set B, and brings its MAPE to 7.2%, level with the constant.

# 6. DISCUSSION

The same network can be described as accurate to 7% or as worse than a fixed guess, depending on the test. Both descriptions are correct. On familiar days, over ranges from tens to hundreds of metres, the image clearly carries the height and the constant fails. On unseen sessions, where all flights take place near 300 m, the network keeps only part of its skill, and the constant profits from the narrow range. When the height of a held-out session varies by several hundred metres, the order is reversed, and the error of the network is less than a third of that of the constant. Spatial blocking, which already prevents the leakage of a random split, does not reveal this, because the held-out cells were still photographed on the training days. We therefore recommend that work on image-based altitude estimation report results on sessions excluded from training, compare them with a constant taken from the training labels, give the median ratio next to the absolute error, and state the difference between repeated runs of the same recipe. The comparison costs nothing and would show at once whether a low percentage error reflects the method or the flight plan.

This also puts earlier results in perspective. The MAE values of this study (17 m in distribution, 23-33 m on unseen sessions) are several times larger than the 4-6 m of our earlier work (Arık, 2026). The two sets of numbers are not comparable, since the earlier study used DEM-derived labels, other cameras and a random split of augmented images for training and validation, and did not report results by flight day. The present protocol is stricter by design, and we consider its numbers the more realistic estimate of field performance. The same caution applies to the studies reviewed in Section 2, in which test and training conditions are rarely separated by day.

The experiments narrow down why sessions differ without settling it. Range, terrain and proximity to the training data do not explain the loss, since the error stays low at the same range on familiar days, changes sign over the same ground within two days, and is the same with and without nearby images. The remaining candidates are illumination and shadow, haze, soil moisture and vegetation state, and camera settings such as focus. In our data they change together. Separating them requires a design in which the same route is flown repeatedly, at the same heights, under different light and with the camera settings fixed.

For a system that must work in new conditions without any reference, adding flight sessions to the training set was the most effective measure we found, in agreement with cross-site results in other remote-sensing tasks (Weinstein et al., 2020). They did not help in every session, and they did not suffice to beat the constant at a familiar height. Where the approximate height is known, for instance from the flight plan, the present models add little to it. Their potential lies in situations where the height is unknown over a wide range. The two held-out sessions with varying height support this view, with errors of 10% and 16%, but these are errors for a coarse height estimate and not for an altimeter, and they come from development data. Where a rangefinder is available intermittently, about ten readings spread over the mission correct a large bias, but the readings themselves are then a competitor to the image.

Several limitations follow from the data. The study covers one region, one aircraft and camera, and ten weeks of one autumn. The unseen evidence rests on eight sessions flown on six calendar dates, all at similar heights, and the bootstrap intervals over cells do not reflect how few sessions these are. The evidence at varying height rests on two sessions that belonged to the development set when the recipe was chosen, so it is a retrospective test and not one on new flights, and nearby ground had been seen on other days. Apart from the baseline, each recipe was trained once, and only the DINOv3 ViT-B models were tested on set B. The laser label is a point measurement and is itself uncertain over rough terrain and vegetation. Ranges below 60 m are essentially absent from training, and the method fails there. The most useful next step is therefore not another training run but a new test: nadir-only flights along the same route at several heights, under overcast and sunny skies, so that every place is seen from more than one height and a constant prediction cannot succeed.

## 7. CONCLUSIONS

A DINOv3-based regressor trained with laser-rangefinder labels estimates the distance to the surface from a single nadir UAV image with an error of about 7% at new places on familiar days. On eight sessions it had not seen, the error rose to 9.5-11%, and a constant prediction taken from the training labels was more accurate, because these flights all took place near 300 m. On two held-out sessions with ranges between 66 and 569 m the error was 10.0% and 16.4%, against 43% and 52% for the constant, so the network does transfer coarse height information to a new session. Larger backbones, degradation augmentation and contrast normalisation did not remove the difference. Adding three flight sessions to training lowered the error on five later sessions from 9.5% to 8.1%, enough to beat the constant in three of them but not overall. The scale error changed from one day to another over the same ground, varied between flights of the same session, and could be corrected in part with about ten laser references spread over the session. Claims about image-based altitude estimation should rest on unseen sessions, an image-free reference and a wide range of heights. Under these conditions the approach remains promising but is not yet a substitute for an altimeter. For navigation the practical outcome is twofold. A camera can at present indicate the height band in which a vehicle flies, which may serve as a plausibility check on other sensors, but it cannot provide the range that terrain-referenced navigation needs. And the test design used here, with audited laser labels, unseen sessions and an image-free reference, can be applied to other vision-based navigation sensors whose accuracy has so far been reported within single datasets. Further work should repeat one route at several heights and under different light, so that the effects of place, height and flight conditions can be separated.

## ACKNOWLEDGEMENTS

The author thanks Cappadocia University for making its institutional resources available for this work. This work was supported by the Scientific Research Projects Coordination Unit of Cappadocia University under project KÜN.2026-BAGP-031, within which the UAV was purchased. The artificial intelligence tool Claude (Anthropic; mainly the Opus 5.5 model), accessed through Claude Code between October and December 2026, was used to write and run the code, check the results, search the literature and revise the text. The author reviewed and edited all content and takes full responsibility for it.

## COMPETING INTERESTS

The author declares none.

# Supplementary material

Tables S1 to S13 are numbered in the order in which the article mentions them. All values use the corrected laser labels and test-time augmentation. LRF: range measured by the laser rangefinder; MAPE: mean absolute percentage error (%); MAE: mean absolute error (m); ratio: median of prediction / LRF; in-dist.: in-distribution test; unseen A and unseen B: the two sets of unseen sessions; $n$: number of images. Δ (or a column headed by two names) is a paired difference, negative when the first model is better, with a 95% interval from a paired bootstrap over 250 m cells (2,000 resamples); the intervals do not include the variation between training runs, which the rerun rows indicate. Models are named by the sessions of set A added to the training set of the baseline; the selected model is +D1+D3+D4 with the longer schedule at its best epoch. CLAHE: contrast-limited adaptive histogram equalisation.

Table S1. Label audit.

| Set | Frames | With reference | Reference | Within 10% | Beyond 20% | Median error (%) | Median $\lvert$error$\rvert$ (%) | 5th-95th percentile (%) | Oblique readings |
| --- | --- | --- | --- | --- | --- | --- | --- | --- | --- |
| development | 13314 | 12520 | stereo | 12287 | 48 | −0.75 | 1.18 | −4.7 to +4.2 | 31 |
| unseen A and low altitude | 3061 | 2882 | stereo | 2819 | 14 | −1.04 | 1.31 | −5.4 to +2.7 | 5 |
| unseen B | 4305 | 4305 | surface model | 4267 | 33 | +0.10 | 0.12 | −0.2 to +0.5 | 38 |

Unseen B without the oblique readings (n = 4267): median |error| 0.12%, largest 8.3%, 9 beyond 5%. Oblique readings: laser longer than the surface-model range by 16% to 69%.

Table S2. Gain on D4 by distance to the added training frames.

| Distance of the D4 frame to the nearest added frame | n | Baseline MAPE (%) | +D1+D3 MAPE (%) | ΔMAPE [95% CI] |
| --- | --- | --- | --- | --- |
| ≤ 250 m | 73 | 9.52 | 7.25 | −2.27 [−3.52, −1.11] |
| 250 m to 2 km | 742 | 10.12 | 7.52 | −2.60 [−3.07, −2.14] |
| > 2 km | 262 | 14.59 | 10.53 | −4.06 [−5.12, −3.07] |

Added frames of the +D1+D3 model inside in-distribution test cells: 63, validation cells: 53. In-dist. ΔMAPE vs baseline on the 130 test frames of those cells: +0.41 [−0.18, +0.95]; on the other 913: +0.06 [−0.35, +0.46].

Table S3. Every session: baseline, selected model and constant prediction.

| Set | Session | ID | n | LRF median (m) | LRF SD (m) | Baseline MAPE / ratio | Constant MAPE (278 m) | Baseline r | Selected MAPE / ratio | Constant MAPE (287 m) | Selected r |
|---|---|---|---|---|---|---|---|---|---|---|---|
| in-dist. | 19 Sep, Mustafapaşa | | 16 | 485 | 3.7 | 8.20 / 0.932 | 42.61 | 0.38 | 12.03 / 0.882 | 40.74 | 0.22 |
| in-dist. | 9 Oct, Mustafapaşa | MP | 83 | 249 | 100.0 | 5.26 / 0.997 | 38.49 | 0.98 | 5.84 / 0.988 | 40.28 | 0.99 |
| in-dist. | 10 Oct, Ürgüp | | 78 | 338 | 25.1 | 4.51 / 0.994 | 16.77 | 0.64 | 4.95 / 0.993 | 14.10 | 0.58 |
| in-dist. | 20 Oct, Mustafapaşa | | 69 | 117 | 5.7 | 6.96 / 1.058 | 138.98 | 0.15 | 8.15 / 1.081 | 146.76 | 0.18 |
| in-dist. | 21 Oct, Karlık | | 68 | 278 | 35.9 | 5.96 / 1.012 | 9.73 | 0.80 | 5.85 / 1.012 | 10.36 | 0.82 |
| in-dist. | 23 Oct, Ürgüp | UR | 123 | 190 | 147.3 | 15.26 / 0.996 | 80.10 | 0.98 | 15.21 / 0.998 | 83.74 | 0.98 |
| in-dist. | 24 Oct, Karlık | | 522 | 279 | 103.6 | 6.79 / 1.000 | 45.60 | 0.98 | 6.96 / 0.992 | 47.10 | 0.98 |
| in-dist. | 25 Oct, Damsa valley | D2 | 84 | 302 | 19.3 | 5.62 / 0.996 | 8.56 | 0.56 | 5.71 / 0.998 | 6.46 | 0.52 |
| unseen A | 31 Oct, Damsa valley | D1 | 956 | 286 | 18.2 | 11.55 / 0.933 | 5.77 | 0.34 | (training) | 5.52 | |
| unseen A | 31 Oct, Damsa valley | D3 | 818 | 290 | 19.3 | 10.59 / 0.968 | 6.31 | 0.23 | (training) | 5.70 | |
| unseen A | 1 Nov, Damsa valley | D4 | 1077 | 313 | 21.7 | 11.17 / 0.910 | 9.98 | 0.38 | (training) | 8.18 | |
| unseen B | 18 Nov, Damsa valley | D5a | 409 | 290 | 21.7 | 12.11 / 0.892 | 7.17 | 0.30 | 4.95 / 1.019 | 6.70 | 0.68 |
| unseen B | 20 Nov, Damsa valley | D5b | 1000 | 296 | 17.5 | 9.28 / 1.061 | 6.76 | 0.47 | 10.89 / 1.090 | 5.37 | 0.49 |
| unseen B | 20 Nov, Damsa valley | D6 | 828 | 298 | 20.5 | 10.30 / 0.951 | 7.31 | 0.54 | 7.64 / 1.034 | 6.42 | 0.56 |
| unseen B | 22 Nov, Karlık-Tağar | KT | 939 | 291 | 25.4 | 9.74 / 0.953 | 8.20 | 0.60 | 7.31 / 1.019 | 7.95 | 0.67 |
| unseen B | 25 Nov, Damsa valley | D7 | 1091 | 304 | 28.7 | 7.99 / 0.980 | 9.92 | 0.65 | 7.88 / 1.015 | 9.23 | 0.66 |

r = Pearson correlation of prediction and laser range within the session.

Table S4. Spread of the flight mean errors.

| Model | Set | Flights | Flight mean signed error, min to max (%) | SD over flights (points) | Share between flights of the same session (%) | Flights where the model beats the constant |
|---|---|---|---|---|---|---|
| Baseline | unseen A | 11 | −12.4 to +0.9 | 4.15 | 63 | 2 of 11 |
| Baseline | unseen B | 20 | −13.8 to +8.9 | 6.30 | 25 | 6 of 20 |
| +D1+D3+D4, long (best epoch) | unseen B | 20 | −1.7 to +11.2 | 3.59 | 62 | 11 of 20 |

Each flight counts once. The share is the within-session part of the variance of the flight means.

Table S5. Baseline against the constant prediction by range band.

| Set | Subset | n | Cells | LRF SD (m) | Baseline MAPE / ratio | Constant MAPE / ratio | ΔMAPE baseline − constant [95% CI] | Pearson r (prediction, LRF) |
|---|---|---|---|---|---|---|---|---|
| in-dist. | all ranges | 1043 | 143 | 107.6 | 7.38 / 1.001 | 47.76 / 0.968 | −40.37 [−50.18, −29.92] | 0.98 |
| in-dist. | 250-350 m | 328 | 101 | 28.2 | 5.44 / 1.006 | 10.02 / 0.912 | −4.57 [−5.94, −3.31] | 0.73 |
| in-dist. | 250-300 m | 140 | 55 | 15.5 | 5.49 / 1.018 | 5.18 / 1.016 | +0.30 [−0.75, +1.39] | 0.42 |
| in-dist. | 300-350 m | 188 | 66 | 15.3 | 5.41 / 0.998 | 13.62 / 0.867 | −8.21 [−9.54, −6.79] | 0.50 |
| in-dist. | all, new cells and > 50 m from training | 1042 | 143 | 107.7 | 7.38 / 1.001 | 47.80 / 0.967 | −40.42 [−50.84, −29.40] | 0.98 |
| unseen A | all ranges | 2851 | 668 | 22.5 | 11.13 / 0.927 | 7.51 / 0.944 | +3.62 [+3.13, +4.11] | 0.32 |
| unseen A | 250-350 m | 2793 | 665 | 21.7 | 11.11 / 0.926 | 7.40 / 0.943 | +3.72 [+3.21, +4.24] | 0.30 |
| unseen A | 250-300 m | 1651 | 468 | 13.5 | 10.52 / 0.949 | 4.23 / 0.986 | +6.29 [+5.75, +6.81] | 0.26 |
| unseen A | 300-350 m | 1142 | 361 | 10.5 | 11.96 / 0.903 | 11.97 / 0.882 | −0.01 [−0.76, +0.74] | 0.06 |
| unseen A | all, new cells and > 50 m from training | 2465 | 581 | 23.1 | 11.13 / 0.925 | 7.84 / 0.940 | +3.29 [+2.77, +3.83] | 0.32 |
| unseen B | all ranges | 4267 | 950 | 23.7 | 9.52 / 0.978 | 8.03 / 0.938 | +1.49 [+1.09, +1.92] | 0.54 |
| unseen B | 250-350 m | 4052 | 932 | 21.4 | 9.38 / 0.976 | 7.70 / 0.932 | +1.68 [+1.24, +2.12] | 0.51 |
| unseen B | 250-300 m | 2157 | 657 | 14.9 | 10.46 / 0.985 | 4.74 / 0.998 | +5.72 [+5.26, +6.22] | 0.43 |
| unseen B | 300-350 m | 1895 | 579 | 7.8 | 8.15 / 0.970 | 11.08 / 0.890 | −2.93 [−3.39, −2.46] | 0.11 |
| unseen B | all, new cells and > 50 m from training | 3911 | 873 | 23.5 | 9.49 / 0.981 | 8.01 / 0.937 | +1.48 [+1.06, +1.91] | 0.53 |

Selected model on unseen B: 353 frames share a 250 m cell with its training set, 194 lie within 50 m; without both ($n = 3879$) MAPE / ratio 8.17 / 1.039, constant 7.20 / 0.967; all frames 8.13 / 1.036, $r = 0.61$.

Table S6. The two varying-height sessions by subset.

| Held-out session | Subset | n | Model MAPE / ratio | Constant MAPE | Nearest-image MAPE |
|---|---|---|---|---|---|
| MP | 0-100 m | 94 | 43.37 / 1.420 | 232.81 | 108.51 |
| MP | 100-150 m | 68 | 13.62 / 1.122 | 135.38 | 200.54 |
| MP | 150-200 m | 214 | 13.40 / 0.963 | 54.48 | 94.90 |
| MP | 200-250 m | 348 | 9.99 / 1.001 | 25.37 | 42.72 |
| MP | 250-300 m | 141 | 6.94 / 1.038 | 4.18 | 38.53 |
| MP | 300-350 m | 264 | 4.78 / 1.019 | 13.94 | 36.62 |
| MP | 350-400 m | 286 | 6.07 / 0.964 | 25.74 | 29.52 |
| MP | 400-450 m | 161 | 3.06 / 1.002 | 31.36 | 16.58 |
| MP | LRF within 10% of the constant | 196 | 7.25 / 1.048 | 5.00 | 37.15 |
| MP | ≤ 250 m from a training image | 951 | 8.68 / 0.984 | 35.89 | 33.04 |
| MP | > 250 m from a training image | 625 | 12.10 / 1.051 | 54.60 | 86.09 |
| MP | nearest training image differs by more than a factor of 1.5 | 773 | 11.75 / 1.015 | 48.28 | 88.50 |
| MP | flight 009 | 1576 | 10.04 / 1.013 | 43.31 | 54.08 |
| UR | 0-100 m | 27 | 68.44 / 1.518 | 205.36 | 188.82 |
| UR | 100-150 m | 188 | 21.94 / 1.033 | 111.38 | 134.19 |
| UR | 150-200 m | 183 | 18.95 / 1.002 | 58.26 | 82.47 |
| UR | 200-250 m | 83 | 16.23 / 1.023 | 20.53 | 46.93 |
| UR | 250-300 m | 83 | 10.22 / 1.035 | 4.66 | 22.95 |
| UR | 300-350 m | 88 | 5.96 / 0.978 | 16.88 | 14.65 |
| UR | 350-400 m | 86 | 8.97 / 0.916 | 27.56 | 20.59 |
| UR | 400-450 m | 178 | 12.90 / 0.875 | 37.08 | 30.23 |
| UR | ≥ 450 m | 326 | 15.93 / 0.843 | 44.81 | 34.41 |
| UR | LRF within 10% of the constant | 88 | 10.55 / 1.047 | 4.97 | 24.94 |
| UR | ≤ 250 m from a training image | 851 | 16.85 / 0.919 | 53.75 | 55.30 |
| UR | > 250 m from a training image | 391 | 15.57 / 0.927 | 47.46 | 60.90 |
| UR | nearest training image differs by more than a factor of 1.5 | 608 | 21.23 / 0.944 | 70.01 | 94.02 |
| UR | flight 001 | 641 | 11.75 / 0.925 | 48.63 | 53.87 |
| UR | flight 003 | 601 | 21.45 / 0.916 | 55.13 | 60.47 |

MP, images whose nearest training image differs by more than a factor of 1.5: regression of log prediction on log laser range 0.85 and on log range of the nearest image 0.07; prediction closer to the laser in 98%. Training labels: largest 569 m, above 450 m 3.6%, below 100 m 0.4%; test images beyond the largest training label: 0. Variance of the log range within cells: 1% of the total. UR, images whose nearest training image differs by more than a factor of 1.5: regression of log prediction on log laser range 0.72 and on log range of the nearest image −0.03; prediction closer to the laser in 82%. Training labels: largest 496 m, above 450 m 1.1%, below 100 m 1.2%; test images beyond the largest training label: 120. Variance of the log range within cells: 2% of the total.

Table S7. Image-level interventions.

| Intervention | Reference | Set | n | MAPE ref (%) | MAPE (%) | ΔMAPE [95% CI] | Ratio ref | Ratio |
|---|---|---|---|---|---|---|---|---|
| Degradation aug. | Baseline | in-dist. | 1043 | 7.38 | 8.28 | +0.90 [+0.24, +1.58] | 1.001 | 1.015 |
| Degradation aug. | Baseline | unseen A | 2851 | 11.13 | 11.26 | +0.13 [−0.19, +0.47] | 0.927 | 0.936 |
| CLAHE 2.0 (test time) | DINOv3-B (raw labels) | unseen A | 2851 | 11.76 | 18.31 | +6.55 [+6.08, +7.02] | 0.922 | 0.824 |
| CLAHE 1.0 (test time) | DINOv3-B (raw labels) | unseen A | 2851 | 11.76 | 15.62 | +3.86 [+3.55, +4.15] | 0.922 | 0.861 |

Table S8. Error by land cover.

| Set | Land cover | n | Cells | Median LRF (m) | Baseline MAPE / ratio | Constant MAPE |
|---|---|---|---|---|---|---|
| in-dist. | built-up | 137 | 14 | 336 | 5.04 / 0.995 | 62.12 |
| in-dist. | built-up edge | 74 | 21 | 339 | 5.59 / 0.982 | 36.18 |
| in-dist. | open terrain | 739 | 123 | 278 | 7.40 / 1.005 | 44.98 |
| in-dist. | tree cover | 12 | 5 | 347 | 9.44 / 1.080 | 33.26 |
| in-dist. | cropland | 81 | 24 | 222 | 12.49 / 1.000 | 61.53 |
| unseen A | built-up | 16 | 7 | 296 | 11.63 / 1.078 | 6.54 |
| unseen A | built-up edge | 119 | 73 | 302 | 11.85 / 0.936 | 7.78 |
| unseen A | open terrain | 2427 | 643 | 293 | 10.61 / 0.930 | 7.28 |
| unseen A | tree cover | 39 | 22 | 309 | 17.22 / 0.864 | 10.66 |
| unseen A | cropland | 208 | 109 | 297 | 11.96 / 0.922 | 7.73 |
| unseen A | water | 42 | 13 | 334 | 28.96 / 0.710 | 16.70 |
| MP held out | built-up | 458 | 32 | 393 | 6.18 / 0.983 | 30.26 |
| MP held out | built-up edge | 162 | 18 | 229 | 9.69 / 1.000 | 33.98 |
| MP held out | open terrain | 831 | 52 | 240 | 12.37 / 1.039 | 52.59 |
| MP held out | tree cover | 32 | 6 | 347 | 4.47 / 1.023 | 19.79 |
| MP held out | cropland | 93 | 10 | 351 | 10.69 / 1.013 | 49.07 |
| UR held out | built-up | 247 | 31 | 441 | 9.38 / 0.921 | 40.95 |
| UR held out | built-up edge | 124 | 32 | 441 | 12.90 / 0.888 | 42.80 |
| UR held out | open terrain | 724 | 89 | 282 | 17.09 / 0.927 | 53.37 |
| UR held out | tree cover | 16 | 4 | 185 | 14.20 / 0.857 | 40.45 |
| UR held out | cropland | 131 | 25 | 177 | 29.82 / 1.082 | 73.24 |

ESA WorldCover 2021 (10 m) inside the image crop seen by the network: built-up if at least 30% of the pixels are built-up, built-up edge at 5-30%, otherwise the dominant cover. MP and UR held out: baseline recipe trained without the session, constant of the same model. MP and UR together: built-up 7.30% (705 images), below 5% built-up 15.29% (1,827 images). Built-up minus below 5% built-up (points of MAPE) within the same session and 50 m range band, bands with at least 10 images of each: both −3.79 [−5.61, −1.98] (518 built-up images); MP −1.46 [−3.26, +0.55] (296 built-up images); UR −6.90 [−9.24, −4.24] (222 built-up images).

Table S9. Unseen set B: five sessions flown after model selection.

| Model | D5a | D5b | D6 | KT | D7 | All MAE (m) | All MAPE (%) | All ratio | ΔMAPE vs baseline [95% CI] | ΔMAPE vs own constant [95% CI] | Mean of session MAPEs (%) |
|---|---|---|---|---|---|---|---|---|---|---|---|
| Constant, 278 m (training median of the baseline) | 7.17 / 0.958 | 6.76 / 0.939 | 7.31 / 0.932 | 8.20 / 0.954 | 9.92 / 0.914 | 23.77 | 8.03 | 0.938 | | | 7.87 |
| Constant, 287 m (training median of the three-session models) | 6.70 / 0.989 | 5.37 / 0.969 | 6.42 / 0.963 | 7.95 / 0.985 | 9.23 / 0.944 | 20.91 | 7.26 | 0.968 | | | 7.14 |
| Baseline | 12.11 / 0.892 | 9.28 / 1.061 | 10.30 / 0.951 | 9.74 / 0.953 | 7.99 / 0.980 | 27.39 | 9.52 | 0.978 | | +1.49 [+1.10, +1.91] | 9.88 |
| Baseline (rerun) | 11.69 / 0.903 | 10.11 / 1.081 | 10.09 / 0.974 | 10.18 / 0.955 | 7.91 / 0.997 | 27.90 | 9.71 | 0.994 | +0.19 [+0.07, +0.32] | +1.68 [+1.25, +2.10] | 10.00 |
| +D1+D3 | 7.59 / 0.940 | 11.50 / 1.098 | 6.89 / 1.006 | 7.05 / 1.004 | 7.69 / 1.015 | 23.77 | 8.28 | 1.022 | −1.24 [−1.55, −0.94] | +0.69 [+0.32, +1.05] | 8.14 |
| +D3+D4 | 4.87 / 1.018 | 9.42 / 1.075 | 6.98 / 1.036 | 7.26 / 1.026 | 6.94 / 1.006 | 21.10 | 7.40 | 1.033 | −2.12 [−2.45, −1.80] | +0.17 [−0.16, +0.49] | 7.10 |
| +D1+D4 | 4.77 / 1.007 | 11.13 / 1.098 | 6.85 / 1.020 | 6.93 / 1.016 | 7.45 / 1.021 | 22.30 | 7.82 | 1.034 | −1.70 [−2.03, −1.36] | +0.53 [+0.19, +0.89] | 7.42 |
| +D1+D3+D4 | 5.15 / 1.025 | 11.41 / 1.105 | 8.87 / 1.061 | 7.82 / 1.044 | 7.77 / 1.032 | 24.49 | 8.60 | 1.055 | −0.92 [−1.32, −0.53] | +1.34 [+0.98, +1.71] | 8.20 |
| +D1+D3+D4, long (best epoch) = selected model | 4.95 / 1.019 | 10.89 / 1.090 | 7.64 / 1.034 | 7.31 / 1.019 | 7.88 / 1.015 | 23.15 | 8.13 | 1.036 | −1.39 [−1.73, −1.06] | +0.87 [+0.54, +1.23] | 7.74 |
| +D1+D3+D4, long (last epoch) | 5.77 / 1.036 | 11.87 / 1.113 | 9.07 / 1.069 | 7.91 / 1.044 | 8.40 / 1.048 | 25.57 | 8.98 | 1.064 | −0.53 [−0.95, −0.13] | +1.73 [+1.34, +2.11] | 8.60 |

Session columns: MAPE (%) / ratio. n = 4267 (D5a 409, D5b 1000, D6 828, KT 939, D7 1091), 950 cells. The selected model was fixed on 13 November 2026, before the first of these flights. Without D5b: selected model 7.29 / 1.022, its constant 7.84 / 0.968.

Table S10. Multi-session models: in-distribution cost and training exposure.

| Model | Views per frame (30 epochs) | In-dist. MAE (m) | In-dist. MAPE (%) | In-dist. ratio | ΔMAPE vs baseline [95% CI] | Train-fit MAPE (%) | Train-fit ΔMAPE [95% CI] |
|---|---|---|---|---|---|---|---|
| Baseline | 52.9 | 16.92 | 7.38 | 1.001 | | 3.48 | |
| Baseline (rerun) | 52.9 | 16.91 | 7.49 | 1.007 | +0.11 [−0.12, +0.34] | 3.44 | −0.03 [−0.18, +0.11] |
| +D1+D3 | 44.5 | 17.63 | 7.49 | 1.011 | +0.11 [−0.26, +0.46] | 4.16 | +0.68 [+0.41, +0.97] |
| +D1+D3+D4 | 40.8 | 18.10 | 7.89 | 1.018 | +0.51 [+0.03, +1.01] | 4.15 | +0.68 [+0.42, +0.96] |
| +D1+D3+D4, long (best epoch) | 53.0 | 17.67 | 7.67 | 0.996 | +0.29 [−0.08, +0.66] | 4.59 | +1.12 [+0.82, +1.41] |
| +D1+D3+D4, long (last epoch) | 53.0 | 17.42 | 7.82 | 1.013 | +0.44 [+0.09, +0.81] | 3.62 | +0.14 [−0.06, +0.36] |

Train-fit: 662 training frames of the development sessions.

Table S11. Same ground on two days (D5a and D5b).

| Model | Shared cells | Frames 18 / 20 Nov | LRF median 18 / 20 Nov (m) | Median \|cell LRF difference\| (m) | 18 Nov MAPE / ratio | 20 Nov MAPE / ratio | Median cell difference in ratio | Cells with higher ratio on 20 Nov |
|---|---|---|---|---|---|---|---|---|
| Baseline | 30 | 136 / 108 | 299 / 293 | 10.4 | 12.23 / 0.883 | 10.38 / 1.097 | +0.192 | 30 |
| Baseline (rerun) | 30 | 136 / 108 | 299 / 293 | 10.4 | 12.53 / 0.887 | 10.13 / 1.089 | +0.189 | 30 |
| +D1+D3+D4, long (best epoch) | 30 | 136 / 108 | 299 / 293 | 10.4 | 3.76 / 1.007 | 11.76 / 1.119 | +0.096 | 28 |

Lens position in the metadata of these images: 18 Nov: 24 (126 images), 27 (10 images); 20 Nov: 27 (7 images), 28 (47 images), 29 (54 images). Flights: 18 Nov: 2; 20 Nov: 1.

Table S12. Scale bias and calibration by session.

| Model | Session | n | Session ratio | Flight ratios (min-max) | Between-flight share of log-ratio variance (%) | Within-flight std of log ratio | MAPE none (%) | MAPE oracle session scale (%) | MAPE 10 random refs (%) | MAPE median of the same 10 refs, no image (%) | MAPE 3 random refs (%) | MAPE first 3 frames per flight (%) |
|---|---|---|---|---|---|---|---|---|---|---|---|---|
| Baseline | D1 | 956 | 0.933 | 0.912-0.980 | 5 | 0.137 | 11.55 | 10.95 | 11.67 | 5.86 | 13.42 | 21.83 (none: 11.35) |
| Baseline | D3 | 818 | 0.968 | 0.904-1.014 | 10 | 0.127 | 10.59 | 10.59 | 11.53 | 6.08 | 12.87 | 13.38 (none: 10.69) |
| Baseline | D4 | 1077 | 0.910 | 0.882-0.931 | 5 | 0.110 | 11.17 | 7.91 | 8.47 | 6.53 | 9.95 | 8.99 (none: 11.29) |
| Baseline (rerun) | D1 | 956 | 0.942 | 0.921-0.984 | 4 | 0.144 | 11.80 | 11.58 | 12.38 | 5.89 | 14.16 | 21.71 (none: 11.61) |
| Baseline (rerun) | D3 | 818 | 0.999 | 0.916-1.041 | 8 | 0.140 | 11.53 | 11.53 | 12.42 | 6.09 | 14.27 | 13.64 (none: 11.61) |
| Baseline (rerun) | D4 | 1077 | 0.920 | 0.897-0.940 | 4 | 0.120 | 10.56 | 8.19 | 8.75 | 6.53 | 10.21 | 9.91 (none: 10.67) |
| +D3+D4 | D1 | 956 | 1.081 | 1.055-1.097 | 7 | 0.074 | 9.62 | 5.74 | 6.10 | 5.86 | 6.89 | 9.23 (none: 9.58) |
| +D1+D4 | D3 | 818 | 1.026 | 0.941-1.051 | 13 | 0.109 | 9.47 | 9.04 | 9.68 | 6.11 | 10.92 | 13.86 (none: 9.37) |
| +D1+D3 | D4 | 1077 | 0.934 | 0.914-0.965 | 7 | 0.086 | 8.23 | 6.17 | 6.56 | 6.56 | 7.45 | 7.40 (none: 8.34) |
| Baseline | D5a | 409 | 0.892 | 0.868-0.937 | 6 | 0.108 | 12.11 | 8.49 | 9.06 | 7.26 | 10.24 | 9.86 (none: 11.76) |
| Baseline | D5b | 1000 | 1.061 | 1.027-1.099 | 9 | 0.095 | 9.28 | 7.19 | 7.70 | 5.18 | 8.75 | 8.38 (none: 9.33) |
| Baseline | D6 | 828 | 0.951 | 0.929-0.969 | 4 | 0.129 | 10.30 | 9.78 | 10.53 | 6.55 | 12.01 | 11.92 (none: 10.48) |
| Baseline | KT | 939 | 0.953 | 0.909-1.000 | 12 | 0.115 | 9.74 | 9.25 | 9.88 | 8.51 | 11.24 | 10.86 (none: 9.79) |
| Baseline | D7 | 1091 | 0.980 | 0.967-1.070 | 2 | 0.106 | 7.99 | 7.97 | 8.51 | 9.57 | 9.69 | 8.84 (none: 8.05) |
| +D1+D3+D4, long (best epoch) | D5a | 409 | 1.019 | 0.998-1.039 | 8 | 0.059 | 4.95 | 4.59 | 4.86 | 7.24 | 5.53 | 5.08 (none: 4.99) |
| +D1+D3+D4, long (best epoch) | D5b | 1000 | 1.090 | 1.058-1.122 | 6 | 0.099 | 10.89 | 6.83 | 7.28 | 5.19 | 8.23 | 7.74 (none: 10.93) |
| +D1+D3+D4, long (best epoch) | D6 | 828 | 1.034 | 1.017-1.069 | 12 | 0.086 | 7.64 | 6.75 | 7.16 | 6.53 | 8.31 | 8.35 (none: 7.72) |
| +D1+D3+D4, long (best epoch) | KT | 939 | 1.019 | 0.990-1.054 | 10 | 0.089 | 7.31 | 6.97 | 7.44 | 8.54 | 8.45 | 7.97 (none: 7.37) |
| +D1+D3+D4, long (best epoch) | D7 | 1091 | 1.015 | 0.999-1.087 | 3 | 0.105 | 7.88 | 7.64 | 8.15 | 9.57 | 9.27 | 8.12 (none: 7.88) |

Scale k = median(LRF / prediction) over the reference frames, applied multiplicatively. Random references: mean of 1000 draws, reference frames excluded from the score; the no-image column assigns the median of the same ten laser readings to every other frame. First-3-frames column is scored on the frames after the first 10 of each flight.

Table S13. Temporal fusion with barometric relative altitude.

| Model | Set | Fusion | n | MAE (m) | MAPE (%) | Ratio | ΔMAE vs single [95% CI] |
|---|---|---|---|---|---|---|---|
| Baseline | in-dist. | single frame | 1043 | 16.92 | 7.38 | 1.001 | |
| Baseline | in-dist. | causal | 1043 | 15.87 | 6.85 | 1.004 | −1.05 [−1.55, −0.54] |
| Baseline | in-dist. | centred | 1043 | 15.69 | 6.81 | 1.003 | −1.24 [−1.61, −0.88] |
| Baseline | unseen A | single frame | 2851 | 32.84 | 11.13 | 0.927 | |
| Baseline | unseen A | causal | 2851 | 30.88 | 10.43 | 0.929 | −1.96 [−2.71, −1.22] |
| Baseline | unseen A | centred | 2851 | 29.10 | 9.80 | 0.927 | −3.74 [−4.30, −3.24] |
| Baseline | unseen B | single frame | 4267 | 27.39 | 9.52 | 0.978 | |
| Baseline | unseen B | causal | 4267 | 26.49 | 9.21 | 0.979 | −0.89 [−1.55, −0.27] |
| Baseline | unseen B | centred | 4267 | 23.87 | 8.30 | 0.979 | −3.52 [−3.93, −3.09] |
| +D1+D3+D4, long (best epoch) | in-dist. | single frame | 1043 | 17.67 | 7.67 | 0.996 | |
| +D1+D3+D4, long (best epoch) | in-dist. | causal | 1043 | 16.58 | 7.18 | 0.997 | −1.09 [−1.54, −0.64] |
| +D1+D3+D4, long (best epoch) | in-dist. | centred | 1043 | 16.28 | 7.09 | 0.995 | −1.39 [−1.83, −1.01] |
| +D1+D3+D4, long (best epoch) | unseen B | single frame | 4267 | 23.15 | 8.13 | 1.036 | |
| +D1+D3+D4, long (best epoch) | unseen B | causal | 4267 | 23.21 | 8.17 | 1.038 | +0.06 [−0.50, +0.60] |
| +D1+D3+D4, long (best epoch) | unseen B | centred | 4267 | 20.44 | 7.21 | 1.036 | −2.71 [−3.05, −2.37] |